\pdfoutput=1
\documentclass{article}

\usepackage{microtype}
\usepackage{graphicx}
\usepackage{subcaption}
\usepackage{booktabs}
\usepackage{multirow}
\usepackage{xcolor}
\usepackage{colortbl}
\usepackage{fvextra}
\usepackage{hyperref}

\usepackage[preprint]{icml2027}

\usepackage{amsmath}
\usepackage{amssymb}
\usepackage{mathtools}
\usepackage{amsthm}
\usepackage[capitalize,noabbrev]{cleveref}

\theoremstyle{plain}
\newtheorem{theorem}{Theorem}[section]
\newtheorem{proposition}[theorem]{Proposition}

\theoremstyle{definition}

\theoremstyle{remark}

\usepackage[textsize=tiny]{todonotes}

\newcommand{\relu}{\mathrm{ReLU}}
\newcommand{\snap}{\tau}
\newcommand{\wall}{\mathrm{wall}}
\newcommand{\on}{\mathrm{on}}

\definecolor{ours}{HTML}{C4471A}\definecolor{avgbg}{HTML}{E3EFFA}
\usepackage[most]{tcolorbox}
\usepackage{fontawesome5}
\definecolor{peachbg}{HTML}{FDF1EB}\definecolor{peachfg}{HTML}{C4471A}
\definecolor{skybg}{HTML}{EAF2FB}\definecolor{skyfg}{HTML}{1C5CAB}
\definecolor{mintbg}{HTML}{E7F6EF}\definecolor{mintfg}{HTML}{0F7D56}
\definecolor{lavbg}{HTML}{EFEDFB}\definecolor{lavfg}{HTML}{4B3BB5}
\definecolor{amberbg}{HTML}{FDF5E3}\definecolor{amberfg}{HTML}{8A5E00}
\definecolor{rosebg}{HTML}{FCEDF4}\definecolor{rosefg}{HTML}{9C1F6C}
\newtcolorbox{insight}[1][]{colback=gray!8, colframe=gray!90, boxrule=0.8pt, arc=2pt,
  left=5pt, right=5pt, top=3pt, bottom=3pt, before skip=6pt, after skip=6pt,
  fontupper=\small, before upper={{\color{ours}\faLightbulb}\hspace{3pt}\ignorespaces}}
\newcommand{\ours}[1]{\textcolor{ours}{\textbf{#1}}}
\definecolor{hanoiyellow}{HTML}{FCF7E3}\definecolor{hanoiblue}{HTML}{E3EFFA}
\DeclareRobustCommand{\hlc}[2]{{\setlength{\fboxsep}{1.2pt}\colorbox{#1}{#2}}}
\newcommand{\wsplogo}{\raisebox{-0.3\height}{\includegraphics[height=1.6em]{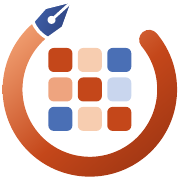}}\hspace{0.3em}}
\usepackage{tikz}
\definecolor{mzwallc}{HTML}{3B3B3B}\definecolor{mzstartc}{HTML}{1B76D2}\definecolor{mzgoalc}{HTML}{1E8A5A}
\DeclareRobustCommand{\mzwall}{\tikz[baseline=0pt]\draw[fill=mzwallc,draw=black,line width=0.3pt] (0,0) rectangle (0.72em,0.72em);}
\DeclareRobustCommand{\mzopen}{\tikz[baseline=0pt]\draw[fill=white,draw=black!45,line width=0.45pt] (0,0) rectangle (0.72em,0.72em);}
\DeclareRobustCommand{\mzstart}{\tikz[baseline=0pt]\fill[mzstartc] (0.36em,0.36em) circle (0.34em);}
\DeclareRobustCommand{\mzgoal}{\tikz[baseline=0pt]\fill[mzgoalc] (0.36em,0.36em) circle (0.34em);}
\DeclareRobustCommand{\stepnum}[1]{\tikz[baseline=(n.base)]\node[circle,fill=black!90,text=white,inner sep=0pt,minimum size=1.08em,font=\sffamily\bfseries\scriptsize](n){#1};}

\icmltitlerunning{Looped Weight-Space Programming}

\begin{document}

\twocolumn[
\icmltitle{\texorpdfstring{\raisebox{\dimexpr-0.5\height+0.3em\relax}{\includegraphics[height=2.8em]{figures/wsp_logo.pdf}}\hspace{0.65em}\begin{tabular}[c]{@{}c@{}}Looped Weight-Space Programming:\\
LLM-Written Transformers for Long Algorithmic Reasoning\end{tabular}}{Looped Weight-Space Programming: LLM-Written Transformers for Long Algorithmic Reasoning}}

\icmlsetsymbol{equal}{*}

\begin{icmlauthorlist}
\icmlauthor{Abdelrahman Elsayed}{equal,mbz}
\icmlauthor{Ahmed Heakl}{equal,mbz}
\icmlauthor{Abdelrahman Shaker}{mbz}
\icmlauthor{Fahad Khan}{mbz}
\icmlauthor{Salman Khan}{mbz}
\end{icmlauthorlist}

\icmlaffiliation{mbz}{Mohamed bin Zayed University of Artificial Intelligence, Abu Dhabi, UAE}

\icmlcorrespondingauthor{Ahmed Heakl}{ahmed.heakl@mbzuai.ac.ae}

\icmlkeywords{looped transformers, weight-space programming, algorithmic reasoning, interpretability, large language models}

\vskip 0.3in
]

\printAffiliationsAndNotice{\icmlEqualContribution}

\begin{abstract}
Large language models (LLMs) can explain an algorithm far better than they can execute it themselves in text. Instead, we ask the LLM to write a single step of the algorithm into the weights of a block, and a looped transformer repeats the block as many times as the input needs. We call this \emph{looped weight-space programming}. On Maze-Hard, a written transformer with 20K weights solves 100\% of the test mazes, yet gradient descent on the same architecture solves 0\%. Even with a $16\times$ wider variant, trained with more computation than the strongest trained baselines, it still solves 0\%. Because the loop repeats a single deterministic step, the written weights generalize far beyond the sizes they were checked on, up to a $100{,}000\times100{,}000$ maze. The same recipe carries to eight more benchmarks, where the written transformers reach 100\% for only \$1 to \$37 in tokens each. We hope this work will encourage the use of written transformers as known solutions for testing optimization and interpretability methods. Code and weights are available on \href{https://github.com/mbzuai-oryx/LoopedWSP}{GitHub}.

\end{abstract}

\section{Introduction}
\label{sec:intro}

\begin{figure}[t]
\centering
\includegraphics[width=\columnwidth]{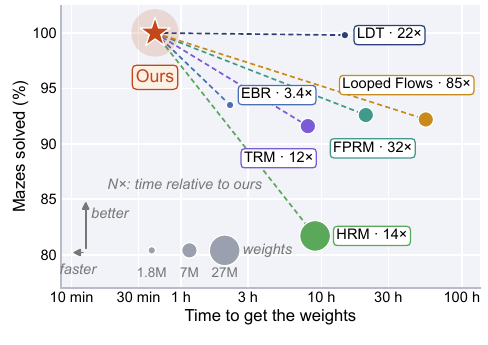}
\caption{\textbf{A transformer with weights written in 39 minutes and no training solves 100\% of the 1,000 test mazes. The trained models we ran take 2 to 55 hours of training and solve fewer.} Bubble size shows the number of weights, 19,936 for ours and 1.8M to 27M for trained models. Training times are from our runs on a single H200 GPU.}
\label{fig:hook}
\end{figure}

A long-standing goal of neural algorithmic reasoning is a network that executes a known algorithm correctly over many steps, including on inputs larger than those seen during training \citep{velickovic2022clrs, ibarz2022generalist}. Large language models (LLMs) illustrate this difficulty. They describe algorithms such as breadth-first search correctly, yet they often fail to carry them out in text, since one wrong step in a long execution invalidates the answer. Reasoning models make fewer errors because they write longer chains of thought. However, they write the chain again for every input. Its length grows with the number of algorithmic steps and can exceed the model's output limit.

Prior work avoids execution in text in three ways. Program-aided methods let the LLM write a program and delegate its execution to an interpreter \citep{gao2023pal, chen2023pot, song2025thinking}, so the network itself never carries out the algorithm. Looped models trained on the task carry out the computation inside the network \citep{wang2025hrm, jolicoeur2025trm, davis2026ldt}, but their accuracy drops on inputs larger than those seen during training \citep{bansal2022endtoend, fan2025looped}. Constructive methods set the weights of a transformer by hand \citep{chiang2022overcoming, backdeluca2024simulation}, by compiling a program \citep{weiss2021thinking, lindner2023tracr, shaw2025alta} or with an LLM \citep{takehi2026wsp, singh2026wsp}. Most LLM-written transformers use a separate layer for each step of the algorithm, which has limited them to short tasks such as multi-digit addition \citep{singh2026wsp}. Where an LLM has written a repeated block, the number of loops is fixed and the inputs are short, such as 3-digit numbers \citep{mehta2026iwsp}. Other looped constructions can run for longer, but they start from programs or weights that people write for a specific algorithm \citep{backdeluca2024simulation, shaw2025alta}.

In this work, we explore how to obtain transformers that execute long algorithms without training on the task and without weights designed by people. We introduce \emph{looped weight-space programming}, in which an LLM writes the weights of a looped transformer \citep{dehghani2019universal, giannou2023looped}. A looped transformer applies the same weight-tied block once per loop. The LLM writes one step of the algorithm into the block (\cref{fig:block}). It first gives a meaning to each of the hidden numbers that a token carries from loop to loop, for example whether the search has reached a given cell. It then sets every weight with a closed-form formula, so that each loop advances the algorithm by one step. Because each hidden number has a meaning stated in advance, the written weights are interpretable by construction. Because the number of loops grows with the input size, the same weights serve larger inputs.

A program run by an interpreter would also solve these tasks, but it says nothing about what a transformer can learn. Written weights show what a transformer can represent, give training a known solution to aim for and give interpretability tools a known answer. We ask two questions. Can a looped transformer solve algorithmic benchmarks on which trained models and LLMs fall short? If so, can gradient descent on the same architecture find such weights? We ask Claude Opus 5.5 to write looped transformers for nine benchmarks, from Maze-Hard and Sudoku-Extreme to CLRS-Text and PlanBench. We also train the same architecture with gradient descent on the same data. Our findings suggest that looped transformers can represent these algorithms, whereas gradient descent struggles to find them. In particular, we find the following.
\begin{itemize}
\item \textbf{The solution exists.} A written transformer with nearly 20K weights solves 100\% of the Maze-Hard test mazes. The strongest trained looped transformer solves 99.8\% with $90\times$ more weights (\cref{fig:hook}). The other tasks also reach 100\% (\cref{tab:main}), at \$1 to \$37 per transformer.
\item \textbf{Training misses it.} Gradient descent on the same architecture solves 0\% of the test mazes, even with more compute than the strongest trained baselines. 

\item \textbf{The written weights generalize.} The LLM checked its maze weights only up to $45\times45$, yet the same block weights solve a $100{,}000\times100{,}000$ maze. Trained models learn on $30\times30$ mazes and solve 0\% from $60\times60$ to $512\times512$. With exact numbers, we prove it correct on any maze with fewer than $10^{40}$ cells.
\item \textbf{The weights are interpretable.} Claude Opus 5.5, GPT-6.2 Sol and Gemini 4 Carbon each recover the full algorithm from the weights, without being told the task.
\end{itemize}

\section{Looped Weight-Space Programming}
\label{sec:method}

\subsection{The Architecture}
\label{sec:frame}

The LLM writes the weights of a fixed architecture inspired by looped transformers \citep{dehghani2019universal, giannou2023looped}. We describe the common architecture shared amongst the tasks we test. The input grid or state is converted into $n$ tokens. Each token starts as the embedding of its character plus an embedding of its position. The position is an index in a sequence, or a row and a column in a grid. The transformer architecture follows the standard decoder-layer design, with attention followed by an MLP. In our case, normalization is omitted. The block is a stack of layers that loops $R$ times with the same weights. $R$ grows with the input size, so larger inputs get more loops. A few transformers instead run a fixed number of loops (\cref{app:limits}). After the last loop, a linear readout picks the highest-scoring character for each token. 

Each loop starts from the hidden state that the previous loop wrote, so small errors can build up over hundreds of loops. Trained looped models often lose accuracy when run for more loops \citep{bansal2022endtoend, yang2026stars}, and their hidden state can grow in size from loop to loop \citep{zai2026glm54}. The written weights stop this growth with two constructions. Each token reads a fixed set of target tokens through its attention heads, such as the four neighbors of a cell in a maze. \emph{(1) Exact lookup} makes an attention head read only its target token, which sits at a fixed offset from the reading token. The head gives the target a score of 0 and every other token a score of $-100$ or lower, so after the softmax the target receives a weight of at least $1 - n e^{-100}$ (\cref{app:lookup}).

\begin{figure}[!ht]
\centering
\includegraphics{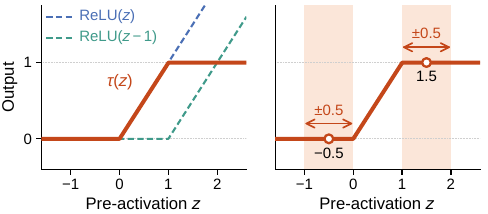}
\caption{\textbf{Snapping with two ReLU neurons.} Left, the difference $\snap(z) = \relu(z) - \relu(z-1)$ is 0 for $z \le 0$ and 1 for $z \ge 1$. Right, the weights keep $z \le -0.5$ when the result should be 0 and $z \ge 1.5$ when it should be 1 (circles). An error below 0.5 in $z$ keeps $z$ inside the shaded band and leaves the output unchanged, so small errors do not accumulate across loops.}
\label{fig:snap}
\end{figure}

\emph{(2) Snapping} sets activations $z$ from the MLP to either 0 or 1 using:
\begin{equation}
\snap(z) = \relu(z) - \relu(z - 1),
\end{equation}
which is 0 for $z \le 0$ and 1 for $z \ge 1$. The weights are set so that $z \ge 1.5$ when the result should be 1 and $z \le -0.5$ when it should be 0. Hence, an error below $0.5$ in $z$ does not change the result (\cref{fig:snap}).

\begin{figure}[!t]
\centering
\includegraphics{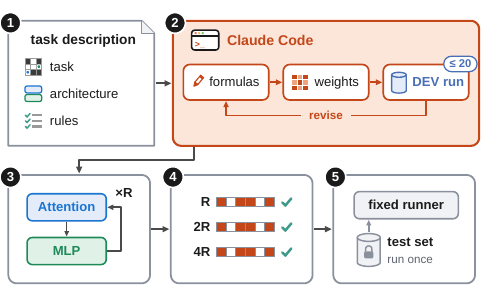}
\caption[The build protocol]{\textbf{The build protocol.} The builder receives a task description \stepnum{1} and writes code that sets each weight by a formula, revising the weights after at most 20 runs on the development set (DEV) \stepnum{2}. The written block is looped $R$ times \stepnum{3} and must give the same answer at $R$, $2R$ and $4R$ loops \stepnum{4}. A fixed runner then runs the hidden test set once \stepnum{5}.}
\label{fig:protocol}
\end{figure}

\subsection{The Build Protocol}
\label{sec:protocol}

Each transformer was written in a single Claude Code session running Claude Opus 5.5 \citep{anthropic2026opus55}. We call this session the builder (\cref{fig:protocol}). The builder receives a prompt with the task, the architecture and the rules \stepnum{1}. Claude Code lets the builder write and run code on its own \stepnum{2}. The builder uses code only to set the weights. Each weight is computed using a formula, and the builder cannot use gradients. It can access a development set (DEV), which is usually the official training split. It can test its model on inputs it makes up, as often as it likes. The written weights form the block of a looped transformer, which runs for $R$ loops \stepnum{3}. The final model must give the same answer at $R$, $2R$ and $4R$ loops on each test input \stepnum{4}, so it cannot depend on stopping at a lucky loop count. To prevent cheating, the test items stay hidden from the builder. To test the written weights, we use a fixed script to run the transformer, so the algorithm is contained entirely in the weights. Each build runs the test set once, after the model is finalized and checked \stepnum{5}. The one exception is a CLRS-Text build whose brief gave the wrong test sizes. It was rebuilt and tested again (\cref{app:clrs}). 

\begin{figure}[t]
\centering
\includegraphics{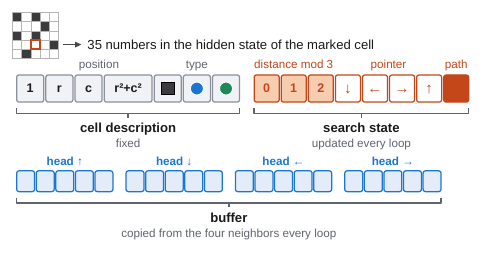}
\caption[The hidden state of a maze cell]{\textbf{The hidden state of a maze cell.} Each cell is a token with 35 hidden numbers in three groups. The cell description holds a constant 1, the row $r$, the column $c$, $r^2+c^2$ and flags for wall \mzwall{}, start \mzstart{} and goal \mzgoal{}. The search state holds the distance to the goal modulo 3, a pointer toward the goal and a path flag. The block rewrites it in every loop. The buffer holds the five search flags that each attention head copies from one neighbor.}
\label{fig:cell}
\end{figure}

\subsection{The Maze Transformer}
\label{sec:maze-design}

\begin{figure*}[t]
\centering
\includegraphics[width=\textwidth]{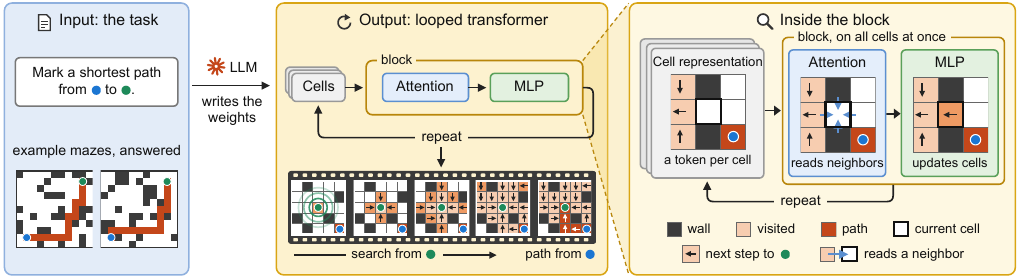}
\caption{\textbf{The LLM takes the task as input and writes the weights of a looped transformer.} The looped transformer runs the same block repeatedly to solve the maze. In each loop, attention reads the neighbors of each cell and the MLP updates the cell. The blue dot is the start and the green dot is the goal.}
\label{fig:block}
\end{figure*}

We take the transformer written for the maze tasks as a case study and explain it in detail. A maze is a grid of walls \mzwall{} and open cells \mzopen{} with a start \mzstart{} and a goal \mzgoal{}. The answer marks the cells of a shortest path from the start to the goal with the character \texttt{o}. To find this path, the maze transformer runs a breadth-first search in two phases (\cref{fig:block}). In the first phase, the search spreads outward from the goal until it reaches the start. In the second phase, the transformer traces the path from the start back to the goal, moving at each cell to the neighbor that lies one step closer to the goal.

Each cell of the maze is a token. Its character is wall, open, start or goal, and its position is its row and column. We represent each cell via 35 hidden numbers composed of three groups (\cref{fig:cell}). The first group describes the cell. It has seven numbers, which are a constant 1, the row index, the column index, the sum of the squares of the row and the column, and three flags that say whether the cell is a wall, the start or the goal. The second group is the search state of the cell, which the block updates in every loop. It consists of eight binary flags. The first three flags store the distance from the cell to the goal modulo 3 as a one-hot vector. All three are zero until the search reaches the cell. The next four flags form a one-hot pointer to the neighbor that lies one step closer to the goal, with one flag for each direction. The last flag indicates whether the cell lies on the output path. The third group is a buffer of 20 entries through which neighboring cells exchange information. In each loop, each of the four attention heads reads one neighbor of the cell (above, below, left or right) and copies five of its search flags into the buffer. The MLP then computes the new search state of the cell from its current search state and the contents of the buffer.

\paragraph{Search as a wave from the goal.}
The search spreads from the goal like a wave. Before the first loop, only the goal is marked as visited. In each loop, the visited cells mark their open neighbors as visited. After loop $t$, the visited cells are therefore the cells within $t$ steps of the goal. To trace the path later, each cell must also know which neighbor is a step closer to the goal. A cell could store its distance to the goal, but distances grow with the maze, and each flag holds only 0 or 1. The cell instead stores the remainder of its distance when divided by 3, in three flags. An open neighbor is either a step closer or a step farther, and the two cases leave different remainders, so the remainder shows which neighbor is closer (\cref{app:maze-proof}).

\paragraph{Pointers and the path.}
Each visited cell sets a pointer to a neighbor that is a step closer to the goal (\cref{fig:block}). A cell joins the path when a neighbor on the path points at it. Once the wave has reached the start, the path therefore follows the arrows from the start to the goal, adding a cell per loop (\cref{fig:block}, bottom strip). The readout writes \texttt{o} on the path cells between start and goal. If a shortest path has $D$ steps, the wave reaches the start at loop $D$ and the path reaches the goal by loop $2D < 2n$, so the maze transformer runs $R = 2n$ loops.

The weights of the block implement the wave, the pointers and the path with exact lookup and snapping (\cref{app:maze-rules} gives the formulas). We prove that the maze transformer is correct. On a maze that has a path from start to goal, it marks a shortest path (\cref{app:maze-proof}). The embeddings for the position indices are written for $128\times128$ mazes, yet using the same formulas we can extend them to $100{,}000\times100{,}000$ mazes (\cref{app:bigmaze}).

\section{Maze Results}
\label{sec:maze}

\begin{table*}[t]
\caption{\textbf{Written transformers match or beat the trained models and LLMs on each task.} Accuracy in \%. The columns under ``Longer than checked'' use inputs larger than those seen in training. The CLRS-Text tests also include some larger inputs. Avg. is the mean of its group, and GD is gradient descent.}
\label{tab:main}
\centering
\scriptsize
\setlength{\tabcolsep}{2.3pt}
\begin{tabular}{@{}l*{10}{c}>{\columncolor{avgbg}}c*{4}{c}>{\columncolor{avgbg}}c@{}}
\toprule
 & \multicolumn{2}{c}{Puzzles} & \multicolumn{2}{c}{BBH} & \multicolumn{2}{c}{BBEH} & \multicolumn{2}{c}{CLRS-Text} & \multicolumn{2}{c}{Planning, SAT} & \multicolumn{1}{c}{} & \multicolumn{5}{c}{Longer than checked} \\
\cmidrule(lr){2-3}\cmidrule(lr){4-5}\cmidrule(lr){6-7}\cmidrule(lr){8-9}\cmidrule(lr){10-11}\cmidrule(l){13-17}
Model & Maze & Sudoku & Bool. & Dyck & Lies & Shuffle & SCC & LCS & Plan & SAT & Avg. & Hanoi & Graph & Parity & Chains & Avg. \\
\midrule
\multicolumn{17}{@{}l}{\textit{Trained on the task}} \\
EBR (1.8M) & 93.5 & 99.6 & 74.8 & 100 & 0.0 & 0.6 & 9.3 & 9.3 & 0.0 & 33.3 & 42.0 & 0 & 0.0 & 55.4 & 1.0 & 14.1 \\
TRM (5--7M) & 91.6 & 79.5 & 99.2 & 100 & 0.0 & 15.0 & 9.4 & 11.0 & 0.0 & 33.3 & 43.9 & 0 & 0.0 & 46.5 & 0.8 & 11.8 \\
HRM (27M) & 81.7 & 55.4 & 100 & 99.6 & 2.2 & 14.4 & 9.4 & 10.6 & 0.0 & 33.3 & 40.7 & 0 & 0.0 & 47.0 & 1.0 & 12.0 \\
FPRM & 92.6 & 94.2 & 100 & 99.2 & 0.0 & 15.6 & 9.6 & 12.3 & 0.0 & 33.3 & 45.7 & 0 & 0.0 & 39.9 & 0.8 & 10.2 \\
Looped Flows & 92.2 & 98.0 & 99.6 & 87.6 & 5.6 & 0.0 & 3.6 & 4.9 & 0.0 & 27.8 & 41.9 & 0 & 0.0 & 94.1 & 1.5 & 23.9 \\
Std.\ transformer (6.4M) & 45.8 & 3.6 & 100 & 100 & 8.3 & 14.4 & 29.0 & 21.6 & 65.6 & 33.3 & 42.2 & 0 & 0.0 & 63.5 & 1.5 & 16.2 \\
Looped transformer (1.7M) & 1.1 & 4.1 & 100 & 100 & 8.3 & 13.9 & 29.2 & 22.2 & 67.1 & 33.3 & 37.9 & 0 & 0.0 & 45.1 & 0.5 & 11.4 \\
Our architecture, GD & 0 & 0.0 & 61.2 & 23.6 & 8.9 & 16.1 & 4.4 & 11.8 & 0.0 & 0.0 & 12.6 & 0 & 0.0 & 47.1 & 1.8 & 12.2 \\
\midrule
\multicolumn{17}{@{}l}{\textit{Language models, no task training}} \\
Claude Opus 5.5 & 26 & 54 & 100 & 100 & 100 & 58 & 96 & 92 & 100 & 87.3 & 81.3 & 100 & 76 & 100 & 100 & 94.0 \\
GPT-5.4 & 16 & 48 & 100 & 100 & 96 & 74 & 92 & 4 & 100 & 78.2 & 70.8 & 66.7 & 100 & 100 & 100 & 91.7 \\
GPT-6.2 Sol & 94 & 56 & 100 & 100 & 96 & 64 & 80 & 92 & 100 & 87.7 & 87.0 & 100 & 100 & 100 & 100 & 100 \\
GPT-5-nano & 0.0 & 2.0 & 100 & 90.0 & 32.0 & 16.0 & 0.0 & 0.0 & 37.5 & 52.9 & 33.0 & 0.0 & 90.0 & 98.0 & 100 & 72.0 \\
gpt-oss-120b & 0.0 & 16.5 & 100 & 96.8 & 85.6 & 42.8 & 21.0 & 0.0 & 88.1 & 38.8 & 49.0 & 0.0 & 97.2 & 99.0 & 100 & 74.0 \\
Qwen3-30B-A3B-Thinking & 0.0 & 0.0 & 100 & 66.0 & 70.0 & 8.0 & 6.0 & 0.0 & 31.5 & 20.7 & 30.2 & 0.0 & 86.0 & 96.0 & 100 & 70.5 \\
Qwen3-32B & 0.0 & 0.0 & 100 & 72.0 & 62.8 & 13.3 & 2.0 & 0.5 & 49.3 & 10.4 & 31.0 & 0.0 & 75.2 & 93.5 & 95.0 & 65.9 \\
GLM-4.5-Air & 0.0 & 0.0 & 100 & 34.0 & 64.0 & 4.0 & 0.0 & 0.0 & 53.7 & 6.3 & 26.2 & 0.0 & 72.0 & 72.0 & 100 & 61.0 \\
Magistral-Small-2509 & 0.0 & 0.0 & 94.0 & 56.0 & 36.0 & 18.0 & 0.0 & 0.0 & 41.4 & 22.7 & 26.8 & 0.0 & 66.0 & 66.0 & 88.0 & 55.0 \\
Phi-4-reasoning-plus & 0.0 & 0.0 & 98.0 & 68.0 & 26.0 & 0.0 & 0.0 & 0.0 & 25.9 & 2.1 & 22.0 & 0.0 & 82.0 & 74.0 & 100 & 64.0 \\
DeepSeek-R1-Qwen3-8B & 0.0 & 0.0 & 100 & 66.0 & 18.0 & 10.0 & 12.0 & 2.0 & 23.7 & 27.1 & 25.9 & 0.0 & 46.0 & 76.0 & 84.0 & 51.5 \\
SmolLM2-360M & 0.0 & 0.0 & 69.6 & 23.6 & 6.1 & 16.1 & 0.0 & 2.5 & 1.0 & 0.0 & 11.9 & 0.0 & 0.0 & 52.5 & 1.0 & 13.4 \\
Pythia-410M & 0.0 & 0.0 & 52.0 & 33.2 & 0.0 & 0.0 & 0.0 & 2.5 & 0.0 & 0.0 & 8.8 & 0.0 & 0.0 & 53.0 & 1.5 & 13.6 \\
\midrule
\wsplogo\ours{Written Transformer (ours)} & \ours{100} & \ours{100} & \ours{100} & \ours{100} & \ours{100} & \ours{100} & \ours{100} & \ours{100} & \ours{100} & \ours{100} & \ours{100} & \ours{100} & \ours{100} & \ours{100} & \ours{100} & \ours{100} \\
\bottomrule
\end{tabular} 
\end{table*}

Maze-Hard \citep{wang2025hrm} holds 1,000 training and 1,000 test mazes of size $30\times30$. Most mazes have several shortest paths. A maze counts as solved when the answer marks one of them \citep{davis2026ldt}. We compare with LLMs (\cref{tab:main}) and with six trained models. They are the Hierarchical Reasoning Model (HRM, \citealt{wang2025hrm}), the Tiny Recursive Model (TRM, \citealt{jolicoeur2025trm}), Lattice Deduction Transformers (LDT, \citealt{davis2026ldt}), Energy-Based Reasoners (EBR, \citealt{chen2026ebr}), Fixed-Point Reasoners (FPRM, \citealt{movahedi2026fprm}) and Looped Flows \citep{suleymanzade2026loopedflows}.

\paragraph{A single block solves Maze-Hard.}
The written transformer solves 100\% of the test mazes. The strongest trained transformer, LDT, has $90\times$ as many weights and solves only 99.8\%. The best LLM, GPT-6.2 Sol, solves $94\%$. The written transformer is also cheap to run. It needs up to $17\times$ fewer operations per maze than HRM and TRM.

\begin{insight}[peach]
To solve a maze, we search for its shortest path. The search takes many steps that each execute the same rule. The LLM can therefore write this rule into a single transformer block, and the transformer loops over it as often as the input needs.
\end{insight}

\paragraph{Far fewer weights suffice.}
To test how small a written transformer can be, we give five new LLM sessions the maze task with a cap on the number of weights, ranging from 40K down to 1K, and no design hints. In every case, the builder meets the cap with a transformer that still solves 100\% of the test mazes (\cref{tab:transformers}). Under the tightest cap, the builder writes a transformer with 928 weights, about $1{,}900\times$ fewer than LDT.

\section{Can Gradient Descent Find These Weights?}
\label{sec:training}

\begin{figure}[!ht]
\centering
\includegraphics[width=\columnwidth]{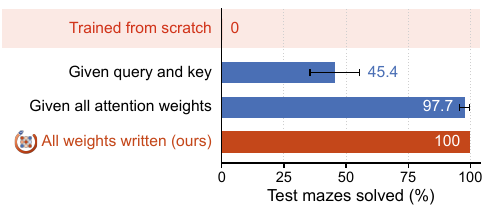}
\caption{\textbf{Training solves 0\% of the test mazes from scratch, and most of them once the attention weights are written.} Each bar keeps more written weights. We train the rest to copy single loops of the written transformer and round values after each loop.}
\label{fig:parts}
\end{figure}

The written transformer shows that a looped transformer of about 20K weights can solve 100\% of the test mazes, so the architecture can hold a solution. Trained models with other architectures solve up to 99.8\% (\cref{fig:hook}). Hence, to test whether training can find the same written weights, we keep the written architecture fixed and ask whether gradient descent can find a solution in it. We test this as a three-level ladder. Each level retains a larger part of the weights from the written transformer and trains the rest (\cref{fig:parts}). At each level, we run the written transformer on training mazes and record its hidden state $h_t$ after each loop $t$. The trained block $f_\theta$ learns to map $h_t$ to $h_{t+1}$ with the loss
\begin{equation}
\mathcal{L}(\theta) = \big\lVert f_\theta(h_t) - h_{t+1} \big\rVert^2,
\end{equation}
averaged over mazes and loops. The three levels are: 
\begin{enumerate}\setlength{\itemsep}{0pt}
\item \textbf{All weights are initialized randomly.} Training must learn both the attention and the MLP from random values. The trained model solves 0\% of the test mazes.
\item \textbf{The query and key weights are given.} We take the written query and key weights, which compute the attention scores. Each head therefore reads the same neighbor as in the written transformer. Training must learn the value and output weights, which set what each head copies, and the MLP. It solves 45.4\%.
\item \textbf{All attention weights are given.} We take the query, key, value and output weights, so each cell receives the same numbers from its four neighbors as in the written transformer. Training must learn only the MLP, which updates the cell. It solves 97.7\%.
\end{enumerate}
Training learns the rule that updates a cell once the cell receives the right numbers from its neighbors. It does not learn the attention exactly, neither which neighbors to read nor what to copy from them. Copying single loops well is not enough. At level 1 the trained model gets 88 to 99\% of the cell changes right in a single loop, yet solves 0\% of the test mazes. The 97.7\% at level 3 needs rounding after each loop. Without it, small errors grow from loop to loop and it solves 0\%. The written transformer needs no rounding, since snapping restores its numbers on each loop (\cref{sec:frame}).

\paragraph{Training on the answers also fails.}
We also train the written architecture from random weights on the maze answers, as HRM and TRM are trained. Training fails even with the aids we give it, such as normalization layers, a model $16\times$ wider, rotary position encodings and labels for the distance and pointer of each cell after each loop (\cref{app:training}). The largest run uses 1,690 PFLOPs, more than EBR (1,160) and LDT (1,300). The best of all runs still solves 0\% of the test mazes.

\begin{insight}[sky]
The written maze transformer solves 100\% of the test mazes. We take the same architecture and train it from random weights with gradient descent. The trained weights solve 0\%. A larger version, trained with more compute than the strongest trained baselines, also solves 0\%.
\end{insight}

\begin{figure}[!t]
\centering
\includegraphics[width=0.86\columnwidth]{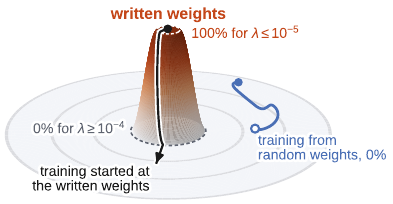}
\caption[The written weights sit on a narrow peak]{\textbf{The written weights sit on a narrow peak.} We show test accuracy against the written maze weights. Blending a share of random weights into them, with $\lambda \ge 10^{-4}$, drops the accuracy to 0\%. Gradient descent from random weights ends at 0\%. When gradient descent starts at the written weights, with the readout as written, it moves off the peak.}
\label{fig:narrow}
\end{figure}

\begin{figure}[!ht]
\centering
\includegraphics[width=\columnwidth]{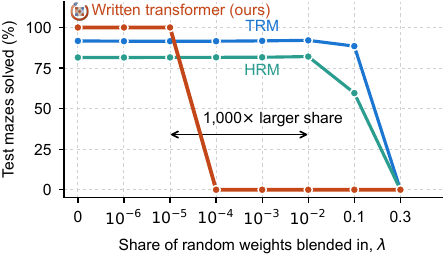}
\caption{\textbf{Trained models tolerate a 1,000$\times$ larger share of random weights.} Test mazes solved with the weights replaced by $(1-\lambda)\,W + \lambda\,W_{\text{random}}$, three seeds. HRM and TRM are the released checkpoints, blended with their own random initial weights.}
\label{fig:noise-trained}
\end{figure}

\textbf{The written solution is a narrow target.}
We blend the written weights with random weights of the same shapes, $W = (1-\lambda)\,W_{\text{written}} + \lambda\,W_{\text{random}}$. The blend solves 100\% of the test mazes for $\lambda \le 10^{-5}$ and 0\% for $\lambda \ge 10^{-4}$ (\cref{fig:narrow}). The released HRM and TRM checkpoints, blended the same way with their own random initial weights, keep their accuracy up to $\lambda = 10^{-2}$ and solve 0\% only at $\lambda = 0.3$ (\cref{fig:noise-trained}). Most of this sensitivity comes from the weights that write the hidden state of a cell. Gradient descent does not repair such a perturbation. Training that starts close to the written weights solves 0\% of the test mazes in all our runs. Even training that starts at the written weights moves away from them. The written readout picks the right symbol, but scores it only slightly higher than the other symbols. The training loss rewards a larger gap, so it keeps changing the weights, and these changes break the algorithm. If we first multiply the readout weights by 20, the loss is almost zero, yet training with AdamW still moves away (\cref{app:training}).

\begin{insight}[sky]
We mix a small share of random weights into the written weights. At a share of 0.01\%, the transformer drops from 100\% to 0\% of the test mazes.
\end{insight}

\textbf{The hard part depends on the task.}
We repeat the ladder on graph search. There, training solves 0\% even when all of the attention is given. It reaches 100\% on each seed only when two of the three MLPs are also given (\cref{tab:graphladder}).

\section{Do Written Transformers Generalize?}
\label{sec:beyond-checked}

The builder checks its transformer only on small inputs. We call these sizes the checking range. A trained model likewise sees only the sizes in its training data. We test both kinds of model outside these sizes, on larger inputs, more loops and longer outputs.

\begin{figure}[t]
\centering
\includegraphics[width=\columnwidth]{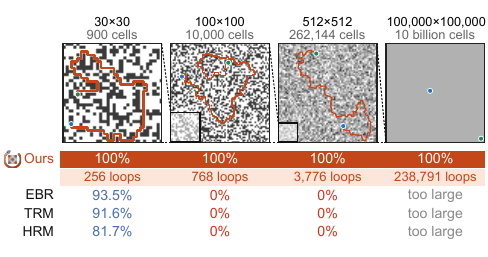}
\caption{\textbf{A single written transformer solves mazes from $30\times30$ to $100{,}000\times100{,}000$ with the same block weights.} The loop counts are the median number of loops needed to solve a maze of each size.}
\label{fig:scale}
\end{figure}

\textbf{Bigger mazes need more loops, not more weights.}
The maze builder checked its transformer on mazes up to $45\times45$. For larger mazes we keep the block weights, extend the position embedding by the same formula and use 64-bit numbers. Running the transformer on very large mazes is slow, so we use two shortcuts that reduce inference time without changing the answer (\cref{app:bigmaze}). First, each cell attends only to its $5\times5$ neighborhood, where all of its attention weight lies. Second, from side 10{,}000 on, each loop recomputes only the cells whose neighborhood changed in the previous loop. With these shortcuts, the transformer finds a shortest path in every larger maze we generated. The largest is a $100{,}000\times100{,}000$ maze of 10 billion cells, whose shortest path has 119,395 steps (\cref{fig:scale,app:bigmaze}).
\begin{figure*}[t]
\centering
\includegraphics[width=\textwidth]{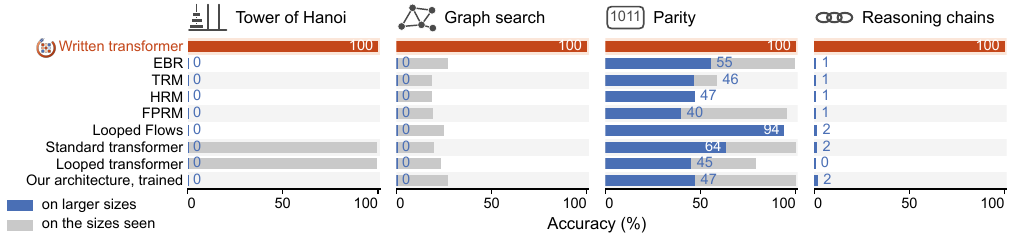}
\caption{\textbf{Written transformers stay at 100\% on larger inputs, where trained models lose accuracy.} The sizes seen are the input sizes used to train the trained models and to check the written transformers. The larger sizes are used only for testing.}
\label{fig:beyond}
\end{figure*}
 The wave advances a single cell per loop at each size, so a larger maze needs more loops and the same block weights. The released HRM, TRM and EBR checkpoints solve 0\% of the mazes from $60\times60$ to $512\times512$. They were trained only on $30\times30$ mazes and loop a fixed number of times, while the written transformer loops more as the maze grows. As text, the largest maze is ten thousand times longer than a million-token context.

\begin{insight}[mint]
The LLM checked its maze transformer only on mazes up to $45 \times 45$. With the same block weights, the transformer finds the shortest path through a $100{,}000 \times 100{,}000$ maze.
\end{insight}

\begin{figure}[!ht]
\centering
\includegraphics{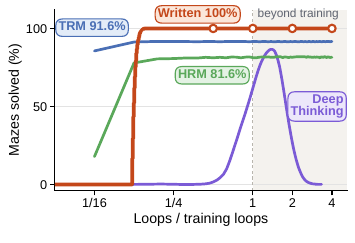}
\caption{\textbf{More loops do not change the answer of the written transformer.} Mazes solved against loops, relative to the loops each model was trained with (1,800 checked loops for the written transformer). DeepThinking ($13\times13$ mazes) peaks and then loses mazes it had solved, and HRM and TRM level off below 100\%.}
\label{fig:loops}
\end{figure}

\textbf{Extra loops do not undo the answer.}
Looped models trained by gradient descent can \emph{overthink} and get worse when run for more loops than in training \citep{bansal2022endtoend, schwarzschild2021can} (\cref{fig:loops}). The written transformer does not drift. This is because, once the path is complete, the update maps the hidden state to itself, and snapping keeps each number exactly 0 or 1, so more loops leave its answer unchanged (\cref{app:maze-proof}).

\textbf{Generalization to larger inputs.}
We test generalization on Tower of Hanoi, graph search, parity and reasoning chains, whose input size is easy to control. We train standard and looped models on the checking range and evaluate them, together with the written transformers, on far larger inputs (\cref{fig:beyond,app:generalization}). The written transformers stay at 100\% on every size we tested, since they run more loops. The Hanoi transformer, for example, was checked only up to 6 disks and solves every size up to 20 disks, which takes over a million moves (\cref{fig:hanoi}). In contrast, the trained models drop to near zero on Tower of Hanoi, graph search and reasoning chains, even with $99\times$ as many weights as the written transformer. On parity, most score 40 to 64\%, close to the 50\% of guessing, while Looped Flows keeps 94.1\%. A looped transformer trained with a recipe designed for larger inputs \citep{fan2025looped} stays at 100\% on parity up to 40 bits and falls to 75\% at 128 bits (\cref{app:generalization}).

\begin{insight}[mint]
On larger inputs, the trained models drop to near zero on three of the four tasks and lose accuracy on the fourth. The written transformers stay at 100\% on all four.
\end{insight}

\section{Why Does the LLM Fail to Execute Algorithms in Text?}
\label{sec:why}

\begin{table}[!ht]
\caption{\textbf{Answering in text, Claude Opus 5.5 solves at most 50\% of the mazes.} Each row changes a single thing from the row above, starting from the prompt of \citet{davis2026ldt}. The rows use the same 50 test mazes, with reasoning effort set to high.}
\label{tab:prompts}
\centering
\small
\begin{tabular}{@{}lr@{}}
\toprule
Prompt & Solved (\%) \\
\midrule
Prompt of \citet{davis2026ldt} & 26 \\
Told how to search & 48 \\
\quad + one cell per token & 44 \\
\quad + answer with the path only & 50 \\
\quad + path only, maze as a list of free cells & 38 \\
\midrule
\wsplogo\textcolor{ours}{Written transformer} & \textcolor{ours}{\textbf{100}} \\
\bottomrule
\end{tabular}
\vspace{-7pt}
\end{table}

Claude Opus 5.5 knows breadth-first search well enough to write it into weights, yet it fails to carry out the same search in text. To understand this gap, we start from the prompt of \citet{davis2026ldt}, which asks Claude to solve the maze directly, and change one factor at a time to give Claude as much help as we can (\cref{tab:prompts}). Describing the search procedure in the prompt nearly doubles accuracy, from 26\% to 48\%. Asking for the path alone, rather than the full maze with the path marked, gives the best result of 50\%. 

\begin{insight}[lav]
Claude Opus 5.5 can describe how to search a maze. When it executes the search itself in text, it solves at most 50\% of the mazes, even with the search steps given in the prompt.
\end{insight}

The problem is execution. A path is right only when each of its steps is right. Even when told how to search, Claude makes its first wrong step a third of the way along the path, at the median. Writing the transformer avoids this. The builder designs a single step and checks it on small inputs, and the looped transformer repeats it.

\begin{figure}[t]
\centering
\includegraphics[width=\columnwidth]{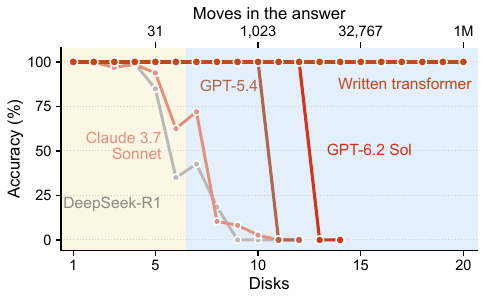}
\caption{\textbf{On Tower of Hanoi, LLMs answering in text lose accuracy as the answer grows, while the written transformer stays at 100\% up to 20 disks.} The \hlc{hanoiyellow}{yellow} region marks the sizes it was checked on during the build. The \hlc{hanoiblue}{blue} region marks the larger sizes, which were used only for testing.}
\label{fig:hanoi}
\end{figure}

Stronger models make fewer mistakes, but each answer still requires a paid model call. Answering one maze in text costs \$0.29 with Claude Opus 5.5 \citep{davis2026ldt} and \$0.09 with GPT-6.2 Sol. The written maze transformer costs \$19 once, about as much as 65 answers from Claude Opus 5.5 or 200 from GPT-6.2 Sol. After that, it solves each new maze without any model call. Answers in text are also limited in length. On Tower of Hanoi, the number of moves doubles with each additional disk. At 13 and 14 disks, GPT-6.2 Sol wrote no moves and replied that the move list would not fit in its output. The written transformer writes the full answer up to 20 disks, which is over a million moves (\cref{fig:hanoi}).

\begin{insight}[lav]
Writing the weights is cheap. The maze transformer cost about \$19 of tokens to write, about as much as Claude Opus 5.5 answering 65 mazes in text.
\end{insight}

\section{Does It Work beyond Mazes?}
\label{sec:beyond}

\begin{figure}[t]
\centering
\includegraphics{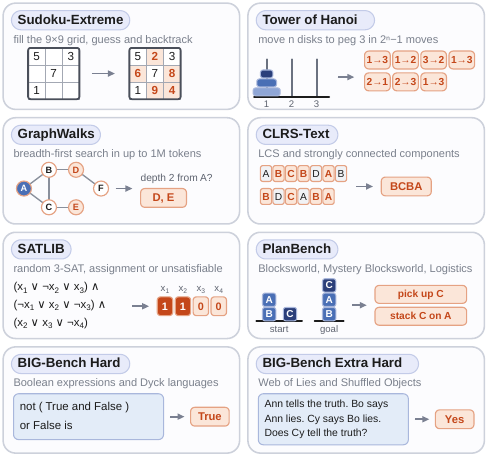}
\caption{\textbf{Qualitative examples of the benchmarks.} The input is drawn in black and blue, and the answer is in orange.}
\label{fig:tasks}
\vspace{-8pt}
\end{figure}

Our recipe works on eight more benchmarks. They are Sudoku-Extreme, Tower of Hanoi, GraphWalks \citep{openai2025graphwalks}, BIG-Bench Hard (BBH) \citep{suzgun2023bbh}, BIG-Bench Extra Hard (BBEH) \citep{kazemi2025bbeh}, CLRS-Text \citep{velickovic2022clrs, markeeva2024clrstext}, SATLIB and PlanBench (\cref{fig:tasks,tab:main,app:tasks}). We chose algorithmic reasoning benchmarks that are hard for LLMs answering in text. A new session wrote the transformers of each benchmark (\cref{app:tasks}). Each transformer follows the pattern of the maze transformer. 

These benchmarks test abilities that mazes do not require, such as backtracking, very long inputs and questions posed in plain text. For example, a hard Sudoku sometimes requires guessing some of the missing numbers. The Sudoku transformer first fills in every digit with a single option in parallel. Afterwards, it guesses a digit for the cell with the fewest options. If the guess leads to a contradiction, it restores the previous grid state before guessing. With this backtracking, it solves 100\% of the test puzzles. On GraphWalks, the transformer runs the breadth-first search of the maze transformer over the nodes of a graph instead of the cells of a grid. It reaches 100\% F1 on prompts of up to a million tokens, compared with 96.2\% F1 for the best LLM result we found (\cref{app:graphwalks}). On BBH and BBEH, four transformers read the question as text and write the answer as text. Each loop performs one simple step, such as simplifying a Boolean operator (\cref{app:bbh}). Frontier LLMs already perform well on most of these tasks, so the written transformers contribute small size and low cost per answer rather than higher accuracy. Finally, the transformers written for two CLRS-Text algorithms, for random 3-SAT \citep{hoos2000satlib} and for three PlanBench domains \citep{valmeekam2023planbench} each reach 100\% (\cref{tab:main}). Claude Opus 5.5 matches them on planning but reaches only 87.3\% on SAT.

\section{Written Weights are Interpretable}
\label{sec:interp}

Interpretability research tries to explain what the internal weights of a trained model mean and which of its parts affect the answer \citep{olah2020zoom, nanda2023grokking}. For a trained model, it is hard to figure out the meaning of these weights. In a written transformer, the LLM wrote the weights, so we know what each hidden number and each neuron does. We use this knowledge for three tests. First, we test whether LLMs can deduce the purpose of a transformer only from its weights. Second, we test whether a standard interpretability method finds the set of neurons that the answer depends on. Third, we test whether understanding the weights lets us change the underlying algorithm by editing a few weights.

\begin{table}[!ht]
\caption{\textbf{LLMs can recover the full design of the maze transformer from its weights.} Each new session receives only the weights and a note on how the network runs them. We evaluate its answer on 11 questions about the design (\cref{tab:rubric}). ``Rotated'' weights keep the same underlying algorithm as the original weights. ``Random'' means we initialize the weights randomly.}
\label{tab:readers}
\centering
\small
\begin{tabular}{@{}lccc@{}}
\toprule
& \multicolumn{3}{c}{Weights} \\
\cmidrule(l){2-4}
Reader & Written & Rotated & Random \\
\midrule
Claude Opus 5.5 & 11/11 & 11/11  & 0/11  \\
GPT-6.2 Sol & 11/11  & 11/11  & 0/11  \\
Gemini 4 Carbon & 11/11  & 11/11  & 0/11  \\
\bottomrule
\end{tabular}
\end{table}

\textbf{LLMs read the design from the weights alone.}
We provide only the weights for new LLM sessions, along with a note on how the network uses them. However, we do not mention that these weights are used to solve mazes or that they have input grids or output paths. In each session, we ask what the network computes, what each hidden number represents, and what each attention head does. We then evaluate the answer on 11 questions about the design (\cref{tab:readers,app:blind}). Claude Opus 5.5, GPT-6.2 Sol, and Gemini 4 Carbon each answer all 11 correctly. We also rotate the weights, which changes every number but computes exactly the same answers. The readers still answer all 11 questions correctly. Given random weights, the readers find no algorithm in them.

\textbf{Testing interpretability tools.}
Since we know what each neuron of a written transformer does, we can test whether existing interpretability tools find the neurons that the answer depends on. To obtain the ground truth, we switch off each MLP neuron of the written transformer one by one and check whether any answer changes. 62 of the 86 neurons change at least one answer. Attribution patching \citep{syed2024attribution} is a common tool that estimates the same effect without switching neurons off. It finds only 12.9\% of these neurons (\cref{app:interp-tools}), because it measures how much the answer moves when a neuron changes very slightly. Because of snapping, a very slight change does not move the answer at all (\cref{fig:snap}), so the tool gives most of these neurons a score of zero. Integrated gradients \citep{sundararajan2017axiomatic} does not rely on a very slight change. Instead, it turns each neuron down from fully on to off in 20 steps and adds up the effect along the way. It therefore captures the jump that snapping causes and finds all of these neurons (\cref{app:interp-tools}). With a known ground truth, the written transformers thus show both when an interpretability tool fails and why.

\begin{figure}[!ht]
\centering
\includegraphics[width=\columnwidth]{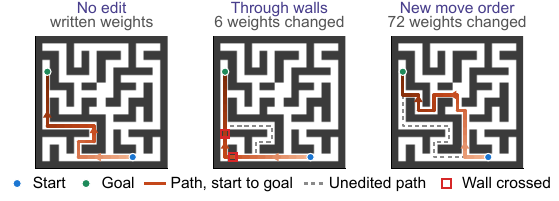}
\caption{\textbf{Editing a few written weights changes the algorithm, with no training.} The first copy may pass through walls, and red squares mark the walls it crosses. When two moves are equally short, the second copy tries the four directions in the reverse order, so it takes a different shortest path. The dashed line is the path of the unedited transformer.}
\label{fig:edits}
\vspace{-8pt}
\end{figure}

\textbf{Knowing the design lets us edit the underlying algorithm.}
Because we know what each weight does, we can change the algorithm by hand, without any training. Changing 4 weights makes the search start from the start cell instead of the goal, and changing 6 weights lets the path pass through walls. Finally, when two neighbors are equally close to the goal, the written transformer moves to the first one in a fixed order, and changing 72 weights reverses this order. Each edited transformer is 100\% correct under its new rule (\cref{fig:edits,app:interp-tools}). In a trained model, such edits would first require finding the weights that implement each step of the algorithm.

\section{Related Work}
\label{sec:related}

\paragraph{Weight-space programming.}
LLMs have edited weights directly \citep{takehi2026wsp} and set the weights of tiny transformers for small algorithmic tasks \citep{singh2026wsp}. In a public leaderboard of tiny transformers for addition, some entries were built with LLM tools \citep{papailiopoulos2026adderboard}. Related work compares this with gradient training \citep{chaubard2026wsp}, writes other networks from a specification \citep{bhattacharjee2026spec2weights}, writes lookup tables \citep{ok2026wsp}, or rescales weights of a trained looped LLM \citep{fan2026altum}. Compilers \citep{weiss2021thinking, lindner2023tracr, turkcan2026loom, shaw2025alta} turn programs written by people or LLMs \citep{weng2024mastering, thurnherr2024tracrbench} into weights, and ALTA and Loom also loop. Tracr and InterpBench \citep{gupta2024interpbench} use such networks, whose circuits are known, as test cases for interpretability tools. Hand-built transformers compute parity \citep{chiang2022overcoming} and, looped, graph algorithms \citep{backdeluca2024simulation}. These start from a program, or from weights set by people. Independently, \citet{mehta2026iwsp} have an LLM write a block that repeats a fixed number of times, on short inputs such as 3-digit numbers. In our work, the LLM writes the weights directly, and the maze transformer loops more on larger mazes, up to $100{,}000\times100{,}000$. The written transformers are exact on the standard benchmarks in \cref{tab:main}, and we use them to show where training breaks.

\paragraph{Looped models and larger inputs.}
Looped transformers can simulate general programs \citep{giannou2023looped}, gain reasoning power with depth \citep{saunshi2025reasoning, geiping2025scaling} and are getting cheaper to run \citep{deng2026lt2}. Trained looped models \citep{wang2025hrm, jolicoeur2025trm, davis2026ldt, chen2026ebr, movahedi2026fprm, suleymanzade2026loopedflows} set the Maze-Hard results we compare against. CRAM \citep{hoover2026cram} solves 99.9\% of Maze-Hard with an energy designed for grid puzzles, where each cell is linked to its neighbors from the start. Our architecture has to learn these links, and \cref{sec:training} shows that this is where its training fails. Trained looped models can overthink \citep{bansal2022endtoend, blayney2026mechanistic, yang2026stars}, and training recipes help them handle larger inputs \citep{fan2025looped, zhang2026recurrent, altabaa2025unlocking, ibarz2022generalist}.

\section{Conclusion}
\label{sec:conclusion}
\label{sec:limits}

A model that cannot execute breadth-first search reliably in text wrote a single search step into the block of a looped transformer, and the weights solve 100\% of the test mazes and generalize to far larger mazes. Gradient descent on the same architecture solves 0\%. For small models on algorithmic tasks, the limit can be finding the right weights, not model size, and written transformers give optimization research a known solution to aim for. For LLMs, writing a single step into weights moves the cost of a long execution from each answer to a single build, and reaches answers too long for text. 

\paragraph{Limitations.}
The approach needs a known algorithm, so it does not suit open-ended tasks such as language modeling. Each written transformer has explicit limits set by its tables, loop rule and precision (\cref{app:limits}). The transformers that read text depend on the wording of their benchmark (\cref{app:bbeh}). The Sudoku transformer pays for its fixed loop budget in compute. All builds used a single LLM, which may know these tasks from its training data. Combining many written modules in a single transformer remains open.

\bibliography{references}

\begin{thebibliography}{61}
\providecommand{\natexlab}[1]{#1}
\providecommand{\url}[1]{\texttt{#1}}
\expandafter\ifx\csname urlstyle\endcsname\relax
  \providecommand{\doi}[1]{doi: #1}\else
  \providecommand{\doi}{doi: \begingroup \urlstyle{rm}\Url}\fi

\bibitem[Altabaa et~al.(2025)Altabaa, Chen, Lafferty, and Yang]{altabaa2025unlocking}
Altabaa, A., Chen, S., Lafferty, J., and Yang, Z.
\newblock {Unlocking Out-of-Distribution Generalization in Transformers via Recursive Latent Space Reasoning}.
\newblock \emph{arXiv preprint arXiv:2510.14095}, 2025.

\bibitem[{Anthropic}(2026)]{anthropic2026opus55}
{Anthropic}.
\newblock {Claude Opus 5.5}.
\newblock \url{https://www.anthropic.com/claude/opus}, 2026.

\bibitem[Back~de Luca \& Fountoulakis(2024)Back~de Luca and Fountoulakis]{backdeluca2024simulation}
Back~de Luca, A. and Fountoulakis, K.
\newblock {Simulation of Graph Algorithms with Looped Transformers}.
\newblock In \emph{International Conference on Machine Learning (ICML)}, 2024.
\newblock arXiv:2402.01107.

\bibitem[Bansal et~al.(2022)Bansal, Schwarzschild, Borgnia, Emam, Huang, Goldblum, and Goldstein]{bansal2022endtoend}
Bansal, A., Schwarzschild, A., Borgnia, E., Emam, Z., Huang, F., Goldblum, M., and Goldstein, T.
\newblock {End-to-end Algorithm Synthesis with Recurrent Networks: Logical Extrapolation Without Overthinking}.
\newblock In \emph{Advances in Neural Information Processing Systems (NeurIPS)}, 2022.
\newblock arXiv:2202.05826.

\bibitem[Bhattacharjee et~al.(2026)Bhattacharjee, Farazi, Uddin, Sabrina, and Haider]{bhattacharjee2026spec2weights}
Bhattacharjee, S., Farazi, M.~T., Uddin, M.~N., Sabrina, T., and Haider, C. M.~R.
\newblock {Spec2Weights}: Certifying networks that a language model writes from a specification.
\newblock \emph{arXiv preprint arXiv:2611.34711}, 2026.

\bibitem[Blayney et~al.(2026)Blayney, Arroyo, Obando-Ceron, Castro, Courville, Bronstein, and Dong]{blayney2026mechanistic}
Blayney, H., Arroyo, {\'A}., Obando-Ceron, J., Castro, P.~S., Courville, A., Bronstein, M.~M., and Dong, X.
\newblock {A Mechanistic Analysis of Looped Reasoning Language Models}.
\newblock In \emph{Advances in Neural Information Processing Systems (NeurIPS)}, 2026.
\newblock arXiv:2604.11791.

\bibitem[Chaubard(2026)]{chaubard2026wsp}
Chaubard, F.
\newblock Weight-space programming and gradient optimization on nonconvex algorithmic tasks.
\newblock \url{https://github.com/Fchaubard/WSP-for-turing-complete}, 2026.

\bibitem[Chen et~al.(2023)Chen, Ma, Wang, and Cohen]{chen2023pot}
Chen, W., Ma, X., Wang, X., and Cohen, W.~W.
\newblock {Program of Thoughts Prompting: Disentangling Computation from Reasoning for Numerical Reasoning Tasks}.
\newblock \emph{Transactions on Machine Learning Research}, 2023.
\newblock arXiv:2211.12588.

\bibitem[Chen et~al.(2026)Chen, Gladstone, Li, Ji, and Du]{chen2026ebr}
Chen, W.~X., Gladstone, A., Li, Z.~M., Ji, H., and Du, Y.
\newblock {Energy-Based Reasoners: Your Recurrent Reasoner Should Be an Energy-Based Model}.
\newblock \emph{arXiv preprint arXiv:2611.08977}, 2026.

\bibitem[Chiang \& Cholak(2022)Chiang and Cholak]{chiang2022overcoming}
Chiang, D. and Cholak, P.
\newblock {Overcoming a Theoretical Limitation of Self-Attention}.
\newblock In \emph{Proceedings of the Annual Meeting of the Association for Computational Linguistics (ACL)}, 2022.
\newblock arXiv:2202.12172.

\bibitem[Davis et~al.(2026)Davis, Haller, Alfarano, and Santolucito]{davis2026ldt}
Davis, L., Haller, L., Alfarano, A., and Santolucito, M.
\newblock {Lattice Deduction Transformers}.
\newblock In \emph{Advances in Neural Information Processing Systems (NeurIPS)}, 2026.
\newblock arXiv:2605.08605.

\bibitem[Dehghani et~al.(2019)Dehghani, Gouws, Vinyals, Uszkoreit, and Kaiser]{dehghani2019universal}
Dehghani, M., Gouws, S., Vinyals, O., Uszkoreit, J., and Kaiser, {\L}.
\newblock {Universal Transformers}.
\newblock In \emph{International Conference on Learning Representations (ICLR)}, 2019.
\newblock arXiv:1807.03819.

\bibitem[Deng et~al.(2026)Deng, Zhang, Zhu, Xu, Liu, Ng, and Chen]{deng2026lt2}
Deng, C., Zhang, Y., Zhu, R.-J., Xu, Y., Liu, J., Ng, T. S.~E., and Chen, H.
\newblock {LT2: Linear-Time Looped Transformers}.
\newblock \emph{arXiv preprint arXiv:2605.20670}, 2026.

\bibitem[Fan et~al.(2026)Fan, Wang, He, Yang, Zheng, Mao, Zhu, Li, Wei, Zhong, Yu, Liang, Guo, Cheng, Tang, Zhang, Huang, and Liu]{fan2026altum}
Fan, J., Wang, Z., He, N., Yang, C., Zheng, Q., Mao, A., Zhu, X., Li, Z., Wei, T., Zhong, X., Yu, X., Liang, K., Guo, R., Cheng, C., Tang, Y., Zhang, Z., Huang, X., and Liu, G.
\newblock Language models can manufacture and scale looped transformers via weight rewriting.
\newblock \emph{arXiv preprint arXiv:2611.38273}, 2026.

\bibitem[Fan et~al.(2025)Fan, Du, Ramchandran, and Lee]{fan2025looped}
Fan, Y., Du, Y., Ramchandran, K., and Lee, K.
\newblock {Looped Transformers for Length Generalization}.
\newblock In \emph{International Conference on Learning Representations (ICLR)}, 2025.
\newblock arXiv:2409.15647.

\bibitem[Gao et~al.(2023)Gao, Madaan, Zhou, Alon, Liu, Yang, Callan, and Neubig]{gao2023pal}
Gao, L., Madaan, A., Zhou, S., Alon, U., Liu, P., Yang, Y., Callan, J., and Neubig, G.
\newblock {PAL: Program-aided Language Models}.
\newblock In \emph{International Conference on Machine Learning (ICML)}, 2023.
\newblock arXiv:2211.10435.

\bibitem[Geiping et~al.(2025)Geiping, McLeish, Jain, Kirchenbauer, Singh, Bartoldson, Kailkhura, Bhatele, and Goldstein]{geiping2025scaling}
Geiping, J., McLeish, S., Jain, N., Kirchenbauer, J., Singh, S., Bartoldson, B.~R., Kailkhura, B., Bhatele, A., and Goldstein, T.
\newblock {Scaling up Test-Time Compute with Latent Reasoning: A Recurrent Depth Approach}.
\newblock In \emph{Advances in Neural Information Processing Systems (NeurIPS)}, 2025.

\bibitem[Giannou et~al.(2023)Giannou, Rajput, Sohn, Lee, Lee, and Papailiopoulos]{giannou2023looped}
Giannou, A., Rajput, S., Sohn, J.-y., Lee, K., Lee, J.~D., and Papailiopoulos, D.
\newblock {Looped Transformers as Programmable Computers}.
\newblock In \emph{International Conference on Machine Learning (ICML)}, 2023.
\newblock arXiv:2301.13196.

\bibitem[{Google}(2026)]{google2026gemini4carbon}
{Google}.
\newblock Introducing {Gemini 4 Carbon}.
\newblock \url{https://blog.google/innovation-and-ai/models-and-research/gemini-models/introducing-gemini-4-carbon/}, October 2026.

\bibitem[Gupta et~al.(2024)Gupta, Arcuschin, Kwa, and Garriga-Alonso]{gupta2024interpbench}
Gupta, R., Arcuschin, I., Kwa, T., and Garriga-Alonso, A.
\newblock {InterpBench: Semi-Synthetic Transformers for Evaluating Mechanistic Interpretability Techniques}.
\newblock In \emph{Advances in Neural Information Processing Systems (NeurIPS)}, 2024.
\newblock arXiv:2407.14494.

\bibitem[Hoos \& St{\"u}tzle(2000)Hoos and St{\"u}tzle]{hoos2000satlib}
Hoos, H.~H. and St{\"u}tzle, T.
\newblock {SATLIB}: An online resource for research on {SAT}.
\newblock In \emph{SAT 2000}, pp.\  283--292, 2000.

\bibitem[Hoover et~al.(2026)Hoover, Blayney, and Whittington]{hoover2026cram}
Hoover, B., Blayney, H., and Whittington, J. C.~R.
\newblock Classical energies learn to reason 1,000x faster than looped models.
\newblock \emph{arXiv preprint arXiv:2611.17309}, 2026.

\bibitem[Huben et~al.(2024)Huben, Cunningham, Smith, Ewart, and Sharkey]{huben2024sparse}
Huben, R., Cunningham, H., Smith, L.~R., Ewart, A., and Sharkey, L.
\newblock Sparse autoencoders find highly interpretable features in language models.
\newblock In \emph{International Conference on Learning Representations (ICLR)}, 2024.

\bibitem[Ibarz et~al.(2022)Ibarz, Kurin, Papamakarios, Nikiforou, Bennani, Csord{\'a}s, Dudzik, Bo{\v{s}}njak, Vitvitskyi, Rubanova, Deac, Bevilacqua, Ganin, Blundell, and Veli{\v{c}}kovi{\'c}]{ibarz2022generalist}
Ibarz, B., Kurin, V., Papamakarios, G., Nikiforou, K., Bennani, M., Csord{\'a}s, R., Dudzik, A., Bo{\v{s}}njak, M., Vitvitskyi, A., Rubanova, Y., Deac, A., Bevilacqua, B., Ganin, Y., Blundell, C., and Veli{\v{c}}kovi{\'c}, P.
\newblock {A Generalist Neural Algorithmic Learner}.
\newblock In \emph{Learning on Graphs Conference (LoG)}, 2022.
\newblock arXiv:2209.11142.

\bibitem[Jolicoeur-Martineau(2025)]{jolicoeur2025trm}
Jolicoeur-Martineau, A.
\newblock {Less is More: Recursive Reasoning with Tiny Networks}.
\newblock \emph{arXiv preprint arXiv:2510.04871}, 2025.

\bibitem[Kazemi et~al.(2025)Kazemi, Fatemi, Bansal, Palowitch, Anastasiou, Mehta, Jain, Aglietti, Jindal, Chen, Dikkala, Tyen, Liu, Shalit, Chiappa, Olszewska, Tay, Tran, Le, and Firat]{kazemi2025bbeh}
Kazemi, M., Fatemi, B., Bansal, H., Palowitch, J., Anastasiou, C., Mehta, S.~V., Jain, L.~K., Aglietti, V., Jindal, D., Chen, P., Dikkala, N., Tyen, G., Liu, X., Shalit, U., Chiappa, S., Olszewska, K., Tay, Y., Tran, V.~Q., Le, Q.~V., and Firat, O.
\newblock {BIG-Bench Extra Hard}.
\newblock In \emph{Proceedings of the Annual Meeting of the Association for Computational Linguistics (ACL)}, 2025.
\newblock arXiv:2502.19187.

\bibitem[Lindner et~al.(2023)Lindner, Kram{\'a}r, Farquhar, Rahtz, McGrath, and Mikulik]{lindner2023tracr}
Lindner, D., Kram{\'a}r, J., Farquhar, S., Rahtz, M., McGrath, T., and Mikulik, V.
\newblock {Tracr: Compiled Transformers as a Laboratory for Interpretability}.
\newblock In \emph{Advances in Neural Information Processing Systems (NeurIPS)}, 2023.
\newblock arXiv:2301.05062.

\bibitem[Lou(2026)]{lou2026sotaku}
Lou, C.
\newblock Sotaku.
\newblock \url{https://github.com/chenglou/sotaku}, 2026.

\bibitem[Markeeva et~al.(2024)Markeeva, McLeish, Ibarz, Bounsi, Kozlova, Vitvitskyi, Blundell, Goldstein, Schwarzschild, and Veli{\v{c}}kovi{\'c}]{markeeva2024clrstext}
Markeeva, L., McLeish, S., Ibarz, B., Bounsi, W., Kozlova, O., Vitvitskyi, A., Blundell, C., Goldstein, T., Schwarzschild, A., and Veli{\v{c}}kovi{\'c}, P.
\newblock {The CLRS-Text Algorithmic Reasoning Language Benchmark}.
\newblock \emph{arXiv preprint arXiv:2406.04229}, 2024.

\bibitem[Mehta et~al.(2026)Mehta, Singh, Xu, Antonello, Flinker, Mesgarani, Bonner, Jojic, and Gao]{mehta2026iwsp}
Mehta, Y., Singh, C., Xu, W., Antonello, R.~J., Flinker, A., Mesgarani, N., Bonner, M.~F., Jojic, N., and Gao, J.
\newblock Interpretable weight-space programming builds transparent transformers and brain encoding models.
\newblock \emph{arXiv preprint arXiv:2611.18114}, 2026.

\bibitem[Meyerson et~al.(2025)Meyerson, Paolo, Dailey, Shahrzad, Francon, Hayes, Qiu, Hodjat, and Miikkulainen]{meyerson2025maker}
Meyerson, E., Paolo, G., Dailey, R., Shahrzad, H., Francon, O., Hayes, C.~F., Qiu, X., Hodjat, B., and Miikkulainen, R.
\newblock {Solving a Million-Step LLM Task with Zero Errors}.
\newblock \emph{arXiv preprint arXiv:2511.09030}, 2025.

\bibitem[Movahedi et~al.(2026)Movahedi, Milovanovi{\'c}, Feigin, Theus, Hofmann, Boeva, Rusch, and Orvieto]{movahedi2026fprm}
Movahedi, S., Milovanovi{\'c}, V., Feigin, S.~L., Theus, A., Hofmann, T., Boeva, V., Rusch, T.~K., and Orvieto, A.
\newblock {Fixed-Point Reasoners: Stable and Adaptive Deep Looped Transformers}.
\newblock In \emph{Advances in Neural Information Processing Systems (NeurIPS)}, 2026.

\bibitem[Nanda et~al.(2023)Nanda, Chan, Lieberum, Smith, and Steinhardt]{nanda2023grokking}
Nanda, N., Chan, L., Lieberum, T., Smith, J., and Steinhardt, J.
\newblock {Progress measures for grokking via mechanistic interpretability}.
\newblock In \emph{International Conference on Learning Representations (ICLR)}, 2023.
\newblock arXiv:2301.05217.

\bibitem[Ok \& Lee(2026)Ok and Lee]{ok2026wsp}
Ok, H. and Lee, J.
\newblock Weight-space programming doesn't need transformers.
\newblock \emph{arXiv preprint arXiv:2611.22055}, 2026.

\bibitem[Olah et~al.(2020)Olah, Cammarata, Schubert, Goh, Petrov, and Carter]{olah2020zoom}
Olah, C., Cammarata, N., Schubert, L., Goh, G., Petrov, M., and Carter, S.
\newblock Zoom in: An introduction to circuits.
\newblock \emph{Distill}, 2020.
\newblock \doi{10.23915/distill.00024.001}.

\bibitem[{OpenAI}(2025)]{openai2025graphwalks}
{OpenAI}.
\newblock {GraphWalks}.
\newblock \url{https://huggingface.co/datasets/openai/graphwalks}, 2025.

\bibitem[Papailiopoulos(2026)]{papailiopoulos2026adderboard}
Papailiopoulos, D.
\newblock {AdderBoard}: The smallest transformer that adds two 10-digit numbers.
\newblock \url{https://github.com/anadim/AdderBoard}, 2026.

\bibitem[Pushkin \& Abbe(2026)Pushkin and Abbe]{pushkin2026lead}
Pushkin, D. and Abbe, E.
\newblock {LEAD: Breaking the No-Recovery Bottleneck in Long-Horizon Reasoning}.
\newblock \emph{arXiv preprint arXiv:2603.06870}, 2026.

\bibitem[Saunshi et~al.(2025)Saunshi, Dikkala, Li, Kumar, and Reddi]{saunshi2025reasoning}
Saunshi, N., Dikkala, N., Li, Z., Kumar, S., and Reddi, S.~J.
\newblock {Reasoning with Latent Thoughts: On the Power of Looped Transformers}.
\newblock In \emph{International Conference on Learning Representations (ICLR)}, 2025.
\newblock arXiv:2502.17416.

\bibitem[Schwarzschild et~al.(2021)Schwarzschild, Borgnia, Gupta, Huang, Vishkin, Goldblum, and Goldstein]{schwarzschild2021can}
Schwarzschild, A., Borgnia, E., Gupta, A., Huang, F., Vishkin, U., Goldblum, M., and Goldstein, T.
\newblock {Can You Learn an Algorithm? Generalizing from Easy to Hard Problems with Recurrent Networks}.
\newblock In \emph{Advances in Neural Information Processing Systems (NeurIPS)}, 2021.
\newblock arXiv:2106.04537.

\bibitem[Selsam et~al.(2019)Selsam, Lamm, B{\"u}nz, Liang, de~Moura, and Dill]{selsam2019neurosat}
Selsam, D., Lamm, M., B{\"u}nz, B., Liang, P., de~Moura, L., and Dill, D.~L.
\newblock Learning a {SAT} solver from single-bit supervision.
\newblock In \emph{International Conference on Learning Representations}, 2019.

\bibitem[Shaw et~al.(2025)Shaw, Cohan, Eisenstein, Lee, Berant, and Toutanova]{shaw2025alta}
Shaw, P., Cohan, J., Eisenstein, J., Lee, K., Berant, J., and Toutanova, K.
\newblock {ALTA: Compiler-Based Analysis of Transformers}.
\newblock \emph{Transactions on Machine Learning Research}, 2025.
\newblock arXiv:2410.18077.

\bibitem[Shojaee et~al.(2025)Shojaee, Mirzadeh, Alizadeh, Horton, Bengio, and Farajtabar]{shojaee2025illusion}
Shojaee, P., Mirzadeh, I., Alizadeh, K., Horton, M., Bengio, S., and Farajtabar, M.
\newblock {The Illusion of Thinking: Understanding the Strengths and Limitations of Reasoning Models via the Lens of Problem Complexity}.
\newblock In \emph{Advances in Neural Information Processing Systems (NeurIPS)}, 2025.
\newblock arXiv:2506.06941.

\bibitem[Singh(2026)]{singh2026wsp}
Singh, C.
\newblock Weight-space programming from scratch on simple tasks.
\newblock \url{https://csinva.io/weight-space-programming-autoresearch/analyze/toy_examples/report.html}, 2026.

\bibitem[Song et~al.(2025)Song, Yue, and Zhang]{song2025thinking}
Song, Z., Yue, S., and Zhang, J.
\newblock {Thinking Isn't an Illusion: Overcoming the Limitations of Reasoning Models via Tool Augmentations}.
\newblock \emph{arXiv preprint arXiv:2507.17699}, 2025.

\bibitem[Stein et~al.(2025)Stein, Velingker, Naik, and Wong]{stein2025once}
Stein, A., Velingker, N., Naik, M., and Wong, E.
\newblock {Once Upon an Input: Reasoning via Per-Instance Program Synthesis}.
\newblock In \emph{Advances in Neural Information Processing Systems (NeurIPS)}, 2025.
\newblock arXiv:2510.22849.

\bibitem[Suleymanzade et~al.(2026)Suleymanzade, Lee, Eijkelboom, Boffi, Ceylan, and Kim]{suleymanzade2026loopedflows}
Suleymanzade, A., Lee, C., Eijkelboom, F., Boffi, N.~M., Ceylan, {\.I}.~{\.I}., and Kim, J.
\newblock {Thinking with Looped Flows}.
\newblock \emph{arXiv preprint arXiv:2609.11801}, 2026.

\bibitem[Sundararajan et~al.(2017)Sundararajan, Taly, and Yan]{sundararajan2017axiomatic}
Sundararajan, M., Taly, A., and Yan, Q.
\newblock Axiomatic attribution for deep networks.
\newblock In \emph{International Conference on Machine Learning (ICML)}, 2017.

\bibitem[Suzgun et~al.(2023)Suzgun, Scales, Sch{\"a}rli, Gehrmann, Tay, Chung, Chowdhery, Le, Chi, Zhou, and Wei]{suzgun2023bbh}
Suzgun, M., Scales, N., Sch{\"a}rli, N., Gehrmann, S., Tay, Y., Chung, H.~W., Chowdhery, A., Le, Q.~V., Chi, E.~H., Zhou, D., and Wei, J.
\newblock {Challenging BIG-Bench Tasks and Whether Chain-of-Thought Can Solve Them}.
\newblock In \emph{Findings of the Association for Computational Linguistics (ACL)}, 2023.
\newblock arXiv:2210.09261.

\bibitem[Syed et~al.(2024)Syed, Rager, and Conmy]{syed2024attribution}
Syed, A., Rager, C., and Conmy, A.
\newblock Attribution patching outperforms automated circuit discovery.
\newblock In \emph{Proceedings of the BlackboxNLP Workshop on Analyzing and Interpreting Neural Networks for NLP}, 2024.

\bibitem[Takehi et~al.(2026)Takehi, Teoh, Zhang, and Khattab]{takehi2026wsp}
Takehi, R., Teoh, J., Zhang, A., and Khattab, O.
\newblock {Sparks of Weight-Space Programming: LLMs Can Natively Read and Write Neural Network Weights}.
\newblock \url{https://rikiyat.github.io/blog/weight-space-programming/}, 2026.
\newblock Blog post, MIT CSAIL.

\bibitem[Thurnherr \& Scheurer(2024)Thurnherr and Scheurer]{thurnherr2024tracrbench}
Thurnherr, H. and Scheurer, J.
\newblock {TracrBench: Generating Interpretability Testbeds with Large Language Models}.
\newblock In \emph{ICML Workshop on Mechanistic Interpretability}, 2024.

\bibitem[Turkcan(2026)]{turkcan2026loom}
Turkcan, M.~K.
\newblock Loom: A scalable analytical neural computer architecture.
\newblock \emph{arXiv preprint arXiv:2604.08816}, 2026.

\bibitem[Valmeekam et~al.(2023)Valmeekam, Marquez, Olmo, Sreedharan, and Kambhampati]{valmeekam2023planbench}
Valmeekam, K., Marquez, M., Olmo, A., Sreedharan, S., and Kambhampati, S.
\newblock {PlanBench: An Extensible Benchmark for Evaluating Large Language Models on Planning and Reasoning about Change}.
\newblock In \emph{Advances in Neural Information Processing Systems (NeurIPS) Datasets and Benchmarks Track}, 2023.
\newblock arXiv:2206.10498.

\bibitem[Veli{\v{c}}kovi{\'c} et~al.(2022)Veli{\v{c}}kovi{\'c}, Badia, Budden, Pascanu, Banino, Dashevskiy, Hadsell, and Blundell]{velickovic2022clrs}
Veli{\v{c}}kovi{\'c}, P., Badia, A.~P., Budden, D., Pascanu, R., Banino, A., Dashevskiy, M., Hadsell, R., and Blundell, C.
\newblock {The CLRS Algorithmic Reasoning Benchmark}.
\newblock In \emph{International Conference on Machine Learning (ICML)}, 2022.
\newblock arXiv:2205.15659.

\bibitem[Wang et~al.(2025)Wang, Li, Sun, Chen, Liu, Wu, Lu, Song, and {Abbasi Yadkori}]{wang2025hrm}
Wang, G., Li, J., Sun, Y., Chen, X., Liu, C., Wu, Y., Lu, M., Song, S., and {Abbasi Yadkori}, Y.
\newblock {Hierarchical Reasoning Model}.
\newblock \emph{arXiv preprint arXiv:2506.21734}, 2025.

\bibitem[Weiss et~al.(2021)Weiss, Goldberg, and Yahav]{weiss2021thinking}
Weiss, G., Goldberg, Y., and Yahav, E.
\newblock {Thinking Like Transformers}.
\newblock In \emph{International Conference on Machine Learning (ICML)}, 2021.
\newblock arXiv:2106.06981.

\bibitem[Weng et~al.(2024)Weng, Zhu, Xia, Li, He, Liu, and Zhao]{weng2024mastering}
Weng, Y., Zhu, M., Xia, F., Li, B., He, S., Liu, K., and Zhao, J.
\newblock {Mastering Symbolic Operations: Augmenting Language Models with Compiled Neural Networks}.
\newblock In \emph{International Conference on Learning Representations (ICLR)}, 2024.
\newblock arXiv:2304.01665.

\bibitem[Yang et~al.(2026)Yang, Han, Zhang, Wei, Shao, Guo, and Li]{yang2026stars}
Yang, X.-W., Han, Z., Zhang, X.-H., Wei, W.-D., Shao, J.-J., Guo, L.-Z., and Li, Y.-F.
\newblock {Stabilizing Recurrent Dynamics for Test-Time Scalable Latent Reasoning in Looped Language Models}.
\newblock In \emph{International Conference on Machine Learning (ICML)}, 2026.
\newblock arXiv:2605.26733.

\bibitem[{Z.ai}(2026)]{zai2026glm54}
{Z.ai}.
\newblock {GLM-5.4}.
\newblock \url{https://docs.z.ai/guides/llm/glm-5.4}, 2026.

\bibitem[Zhang et~al.(2026)Zhang, Feng, Qin, Kung, and Wang]{zhang2026recurrent}
Zhang, Y., Feng, J., Qin, S., Kung, S.-Y., and Wang, M.
\newblock {Recurrent Looped Transformer}.
\newblock \emph{arXiv preprint arXiv:2610.07591}, 2026.

\end{thebibliography}
\bibliographystyle{icml2027}

\newpage
\appendix
\onecolumn
\section*{\Large Appendix}
\begin{itemize}\setlength{\itemsep}{0pt}
\item \Cref{app:protocol}: build protocol and costs
\item \Cref{app:maze}: the architecture equations and the maze transformer in full, with the correctness proof and the maze brief
\item \Cref{app:limits}: the limits of each transformer
\item \Cref{app:bigmaze}: mazes far larger than Maze-Hard
\item \Cref{app:training}: training runs in detail
\item \Cref{app:generalization}: graph search, parity and reasoning chains in full
\item \Cref{app:tasks}: the other tasks in full, with the source of each cell of \cref{tab:main}
\item \Cref{app:blind}: reading the maze transformer from its weights
\item \Cref{app:interp-tools}: interpretability tools on the written transformers
\end{itemize}

\section{Build Protocol and Costs}
\label{app:protocol}

\paragraph{The briefs.}
Each builder received one brief as its first message. The briefs set the task, the architecture, the rules and the deliverables, which are the code that writes each weight, the weights themselves, a note on what each part of the model computes and the results on the development set (DEV). The Sudoku-Extreme, GraphWalks, CLRS-Text, SATLIB and PlanBench builds and the weight-capped and loop-capped builds worked in isolated folders holding only the brief, the DEV files, a fixed runner (the script that runs the transformer) and a grader, with no web access. Their briefs give no design suggestion, and a separate Claude session checked each transcript against the log of DEV runs. The earlier briefs were written by a Claude Opus 5.5 session, and those for graph search, Tower of Hanoi and BIG-Bench Hard include design ideas from it. That session also wrote the parity and reasoning-chain transformers directly. The briefs are in our repository. We reproduce the maze brief in \cref{app:maze-brief}.

\paragraph{What the builder receives during a build.}
After the brief, a builder received only fixed messages. These were ``continue'', the DEV budget left, the outputs of GPU runs it asked for and answers to questions about the rules. Design questions received ``that's your call''. None of these messages carried a hint about the design.

\paragraph{Costs.}
\Cref{tab:costs} lists the output tokens, cost, build time and number of revision rounds of each build. Each row counts each API response in the session that wrote the transformer, up to the moment it was ready for the test set, so testing is left out. Costs use the API list prices of Claude Opus 5.5, which are \$4 per million input tokens, \$20 per million output tokens, \$0.20 per million cache reads and \$5 per million cache writes. The builds ran on a Claude subscription, so these are list-price equivalents rather than money spent. Most of each cost is cache reads. Build time runs from the brief to the transformer being ready for the test set, with delays on our side removed, and includes the time each builder waited for the runs it requested. Revision rounds are full runs of the transformer on DEV before the test, capped at 20 per build or 60 for the three PlanBench domains. Tests of single parts are not counted.

\begin{table}[h]
\caption{\textbf{The cost of writing each transformer.} The first group holds the transformers of \cref{sec:maze,sec:beyond}, the second the CLRS-Text, PlanBench and SATLIB transformers and the third the transformers written under a limit on loops or weights. The Tower of Hanoi session kept no count of its DEV runs, and its row stops where Checker Jumping, written later in the same session, begins.}
\label{tab:costs}
\centering
\small
\begin{tabular}{@{}lrrrr@{}}
\toprule
Transformer & Output tokens & Cost (USD) & Build time & Revision rounds \\
\midrule
Maze-Hard & 196,771 & 18.71 & 39 min & 3 \\
Sudoku-Extreme & 70,647 & 3.16 & 2 h 22 min & 1 \\
Tower of Hanoi & 122,305 & 4.98 & 27 min & -- \\
GraphWalks & 86,323 & 4.35 & 1 h 57 min & 2 \\
Web of Lies and Shuffled Objects (BBEH) & 501,182 & 37.06 & 3 h 14 min & 4 \\
Boolean Expressions and Dyck Languages (BBH) & 155,871 & 6.38 & 50 min & 3 \\
Graph search & 71,081 & 2.55 & 16 min & 3 \\
\midrule
Strongly connected components (CLRS-Text) & 57,423 & 1.97 & 1 h 43 min & 1 \\
Longest common subsequence (CLRS-Text) & 39,637 & 1.19 & 12 min & 1 \\
Blocksworld, Mystery Blocksworld and Logistics (PlanBench) & 167,477 & 7.94 & 4 h 47 min & 4 \\
Random 3-SAT, three sets (SATLIB) & 221,477 & 11.08 & 4 h 12 min & 4 \\
\midrule
Sudoku-Extreme, at most 1,000 loops & 69,179 & 2.69 & 1 h 47 min & 3 \\
Maze-Hard, at most 1,000 weights & 432,979 & 17.56 & 7 h 32 min & 3 \\
Maze-Hard, at most 5,000 weights & 133,120 & 4.95 & 2 h 38 min & 1 \\
Maze-Hard, at most 10,000 weights & 37,143 & 1.61 & 1 h 45 min & 1 \\
Maze-Hard, at most 20,000 weights & 45,197 & 1.65 & 1 h 39 min & 1 \\
Maze-Hard, at most 40,000 weights & 70,061 & 3.72 & 5 h 26 min & 4 \\
\bottomrule
\end{tabular}
\end{table}

\section{The Architecture and the Maze Transformer in Full}
\label{app:maze}

\subsection{Architecture}
\label{app:arch}

The layer equations and the exact lookup below are the same for all written transformers.

\paragraph{Layer equations.}
The hidden numbers of the $n$ tokens form the hidden state $h \in \mathbb{R}^{n \times d}$, one row per token. Each layer of the block updates $h$ with attention heads, then with a multilayer perceptron (MLP) applied to each token.
\begin{align}
h &\leftarrow h + \textstyle\sum_{i} \mathrm{softmax}\!\big(Q_i K_i^{\top}/\sqrt{d_k} + M\big)\, V_i W_{O,i}, \\
h &\leftarrow h + \relu(h W_1 + b_1)\, W_2 + b_2. \label{eq:mlp}
\end{align}
Head $i$ has queries $Q_i = h W_{Q,i}$, keys $K_i = h W_{K,i}$ and values $V_i = h W_{V,i}$ with $d_k$ columns each, and $W_{O,i}$ maps its output back to $d$ numbers. The mask $M$ is zero, or causal, so that each token reads only itself and earlier tokens. The MLP has weights $W_1, W_2$ and biases $b_1, b_2$, and there is no normalization layer.

\paragraph{Exact lookup.}
\label{app:lookup}
The position of each token $u$ gives it integer coordinates $p_u$. A head at token $c$ has its target a fixed step $\delta$ away, at $q = p_c + \delta$ (\cref{sec:frame}). For a head that reads the token one row down in a grid, $\delta = (1, 0)$. The head scores each token $u$ by $-s\lVert p_u - q\rVert^2$, with a scale $s$ that is 100 in the maze transformer. The score is 0 at the target and at most $-s$ at the other tokens, since two different integer points are at least 1 apart, so the softmax puts a weight of at least $1 - n e^{-s}$ on the target. Expanding the square gives
\begin{equation}
-s\lVert p_u - q \rVert^2 = \underbrace{(2s\,q,\, -s)}_{\text{query of } c} \cdot \underbrace{(p_u,\, \lVert p_u \rVert^2)}_{\text{key of } u} - \, s\lVert q \rVert^2 .
\end{equation}
The position embedding of each token stores its coordinates, their squared norm and a constant 1. The query $(2s\,p_c + 2s\,\delta,\, -s)$ is therefore a linear function of the hidden state of $c$, with the constant 1 supplying $2s\,\delta$ and $-s$, and the key is a linear function of the hidden state of $u$. The weights $W_{Q,i}$ and $W_{K,i}$ produce them, with $\sqrt{d_k}$ folded into $W_{Q,i}$. The last term depends only on $c$, so it shifts each score of $c$ by the same amount, which leaves the softmax unchanged.

\subsection{Update Rules}
\label{app:maze-rules}

This section gives the wave, pointer and path updates of the maze transformer, with the reason for each term.

\paragraph{The wave.}
Let $d(c)$ be the fewest steps from cell $c$ to the goal through open cells. Each cell has three visited flags. A visited cell has the flag $m_k(c)$ on, where $k = d(c) \bmod 3$. The goal starts with $m_0 = 1$, and the other flags start at 0. Let $a_k(c)$ be the number of neighbors of $c$ with $m_k$ on. Let $b(c)$ be 1 if $c$ is a wall or already visited, and 0 otherwise. On each loop, a pair of neurons for each $k$ computes
\begin{equation}
m_{k+1}(c) \mathrel{+}= \snap\big(2\,a_k(c) - 8\,b(c) - \tfrac12\big),
\end{equation}
where $\mathrel{+}=$ adds to the flag and indices are modulo 3. For an open, unvisited cell, the argument is at least $1.5$ if a neighbor has $m_k$ on and $-0.5$ if not. For a wall or a visited cell, the $-8$ outweighs the at most 8 from four neighbors. So loop $t$ visits the cells with $d(c) = t$.

\paragraph{Pointers.}
Write $\delta_1, \dots, \delta_4$ for the directions down, left, right and up, $u_\delta$ for the neighbor of $c$ in direction $\delta$, and $\pi_\delta(c)$ for the flag that $c$ points to $u_\delta$. Let $e_{jk}(c) = \sum_{i<j} m_{k-1}(u_{\delta_i})$ count the earlier directions whose neighbor has residue $k - 1$, where the residue of a cell is its distance to the goal modulo 3. A pair of neurons for each direction $j$ and residue $k$, 24 in all, computes
\begin{equation}
\pi_{\delta_j}(c) = \sum_{k=0}^{2} \snap\big(2\,m_k(c) + 2\,m_{k-1}(u_{\delta_j}) - 2\,e_{jk}(c) - 2.5\big),
\end{equation}
with indices modulo 3. In the term for $k$, the cell $c$ having residue $k$ adds 2 and its neighbor $u_{\delta_j}$ having residue $k - 1$ adds 2, so the argument is $1.5$ when both hold. Each earlier direction whose neighbor also has residue $k - 1$ subtracts 2, which brings the argument to at most $-0.5$. If either condition fails, the argument is at most $-0.5$ as well. Only the $k$ equal to the residue of $c$ can fire, so a visited cell other than the goal points in exactly one direction, the first that leads a step closer to the goal. Eight more neurons remove the pointer of the previous loop, so each loop writes the pointer afresh.

\paragraph{The path.}
The path flag $\on(c)$ starts at 1 for the start and at 0 elsewhere. Seen from its neighbor $u_\delta$, the cell $c$ lies in direction $-\delta$, so $u_\delta$ points at $c$ when $\pi_{-\delta}(u_\delta) = 1$. A pair of neurons for each direction, 8 in all, computes
\begin{equation}
\on(c) \mathrel{+}= \sum_{\delta} \snap\big(2\,\on(u_\delta) + 2\,\pi_{-\delta}(u_\delta) - 2\,\on(c) - 2.5\big).
\end{equation}
The term for $\delta$ is $1.5$ when $u_\delta$ is on the path, $u_\delta$ points at $c$ and $c$ is not yet on the path, and at most $-0.5$ otherwise, so a cell joins the path once and never leaves it.

\paragraph{Clean-up.}
The 20 numbers of the buffer hold what the four heads copied from the neighbors. These copied numbers must be 0 again before the next loop. For each copied number $x$, a pair of neurons computes
\begin{equation}
x \mathrel{+}= \relu(-x) - \relu(x),
\end{equation}
which sets $x$ to 0, since $\relu(x) - \relu(-x) = x$. This takes 40 neurons for the 20 copied numbers. All neurons of the MLP read the hidden numbers before any of them changes, so the wave, pointer and path neurons still see the copies. The eight neurons that remove the previous pointer have the same form.

\paragraph{The readout.}
At each cell, the readout scores the five output characters by
\begin{equation}
\ell_{\#} = \wall, \quad \ell_{\text{space}} = 1 - \wall - \mathrm{start} - \mathrm{goal}, \quad \ell_{S} = 3\,\mathrm{start}, \quad \ell_{G} = 3\,\mathrm{goal}, \quad \ell_{o} = 2\,\on,
\end{equation}
where $\wall$, $\mathrm{start}$ and $\mathrm{goal}$ are the three flags that describe the cell and $\on$ is its path flag. It writes the character with the highest score.

\subsection{Correctness}
\label{app:maze-proof}

\begin{proposition}
\label{prop:maze}
Let a maze of $n$ cells have a path from start to goal, let its shortest paths have $D$ steps, let $n < 10^{40}$, and let the position embedding be extended by the same formula to cover the maze. If $R \ge 2D$, the maze transformer writes the shortest path whose moves come first in the order down, left, right, up, which is how the dataset breaks ties.
\end{proposition}
We prove \cref{prop:maze}, treating each number as exact. Within a single loop, the four heads read the values that the previous loop wrote, after which all 86 neurons (6 for the wave, 24 and 8 for the pointers, 8 for the path and 40 that clear the copied numbers) update the cell in parallel.

\paragraph{Exact copies.}
By the exact lookup of \cref{app:arch}, each head puts a weight of at least $1 - n e^{-100}$ on its target, the cell at $c + \delta$. For $n \le 128^2$ the total weight on other cells is below $10^{-39}$, and for the $10^{10}$ cells of a $100{,}000\times100{,}000$ maze it is below $4\times10^{-34}$. The copied values are binary, so for $n \le 128^2$ each copied number is within $10^{-39}$ of the true one. Each argument of $\snap$ reads copied numbers with total weight at most 8, so its error is below $8 n e^{-100} < 0.5$ for each $n < 10^{40}$. When $c + \delta$ lies outside the grid, the closest position is $c$ itself, so the head copies the numbers of $c$. These self-copies leave each update unchanged, because a visited cell is blocked by the residue it already holds, a cell holds at most one residue, and the path term cancels as shown below.

\paragraph{Margins.}
Each argument of $\snap$ in the wave, pointer and path updates is at least $1.5$ when the intended condition holds and at most $-0.5$ otherwise, given exact binary inputs. An error below $0.5$ therefore leaves each output of $\snap$ at the same value, so the binary state after each loop is exact, and the 40 clean-up neurons reset the copied numbers to exactly 0 before the next loop.

\paragraph{The wave.}
We show by induction that after loop $t$ a cell $c$ has $m_k(c) = 1$ if and only if $c$ is open, $d(c) \le t$ and $d(c) \equiv k \pmod 3$, with its other visited flags at 0. The goal satisfies this at $t = 0$ from the embedding. Suppose it holds after loop $t$. An unvisited open cell $c$ with a visited neighbor $u$ has $d(c) > t \ge d(u)$, and $|d(c) - d(u)| = 1$ gives $d(c) = t + 1$ and $d(u) = t$. All visited neighbors of $c$ therefore share the residue $k = t \bmod 3$, so only the wave argument for residue $k$ reaches $1.5$ and $c$ receives residue $(t+1) \bmod 3$. A wall or an already visited cell receives a penalty of at least 8 against a neighbor sum of at most 8, so its argument stays at or below $-0.5$.

\paragraph{The pointers.}
Let $c$ be a visited cell with residue $k$, other than the goal $G$. The distances of two open neighbors $u$ and $c$ differ by at most one, and by exactly one, since each grid step changes the parity of the row plus the column and hence of the distance. The two cases $d(u) = d(c) \pm 1$ differ by 2, which 3 does not divide, so a visited neighbor $u$ has residue $k - 1$ if and only if $d(u) = d(c) - 1$. Modulo 2 would not separate the two cases. All such neighbors were visited at loop $d(c) - 1$, before $c$ was, so the pointer neurons see them as soon as $c$ is visited. The term $-2\,e_{jk}(c)$ disables direction $\delta_j$ whenever an earlier direction qualifies, so $c$ points to the first qualifying neighbor in the order down, left, right, up. The goal has no neighbor at distance $-1$ and points nowhere.

\paragraph{The path.}
The start $S$ begins with $\on(S) = 1$. A cell joins the path only when a neighbor on the path points at it, and the term $-2\,\on(c)$ prevents a second addition. By induction, the path cells always form the start of the pointer chain from $S$, which decreases the distance by one at each step and therefore ends at $G$ after $D$ steps. When a head copies $c$ itself at the border, the path argument becomes $2\,\pi_{-\delta}(c) - 2.5 \le -0.5$, which adds nothing. The pointer chain from $S$ is the move sequence that is smallest in the order down, left, right, up among shortest paths, which is the tie-break of the dataset.

\paragraph{Timing.}
The start is visited at loop $D$ and its pointer appears at loop $D+1$. Each later loop adds the next cell of the chain, so the last cell before $G$ joins the path by loop $2D$, at which point the readout shows the complete path. After that, the wave may still visit cells farther than $D$ from the goal, but no path cell points to them, so the readout stays the same for each $R \ge 2D$. Since $D \le n - 1$, the rule $R = 2n$ covers each solvable maze of $n$ cells.

\paragraph{The readout.}
A pointer leads only to a visited cell, and a wall is never visited, so a wall never joins the path. It scores 1 for wall and 0 for each other character, so it stays a wall. The start scores 3 for start against 2 for \texttt{o}, and the goal scores 3 for goal against at most 2 for \texttt{o}, so both keep their character. An open cell scores 1 for open, and 2 for \texttt{o} once it is on the path. The output is therefore the input with \texttt{o} on the path cells between start and goal.

\paragraph{Floating point.}
The proof uses exact numbers, while the Maze-Hard runs use 32-bit floating-point numbers. On the 1,000 development mazes, a 32-bit run and a 64-bit run end in the same hidden state on each maze.

\subsection{The Maze Brief}
\label{app:maze-brief}
This is the first message the maze builder received. It refers to earlier written transformers in the shared project folder. Exp B (parity and multi-hop lookup) gives the parity and chains transformers of \cref{tab:main}, and Exp C gives the graph transformer. A small Sudoku transformer that propagates constraints supplied its explanation file as a format example. Claude wrote all of these before the maze build. The Sudoku-Extreme transformer of \cref{app:sudoku} is a later build in an isolated folder. We removed only details of our compute setup, such as machine names and paths, and replaced non-ASCII symbols with ASCII ones.

{\scriptsize
\begin{Verbatim}
[Shareable version of the brief given to the builder (Claude Opus 5.5). Only details of our compute setup (machine names, accounts, paths, job ids) were removed or made generic; the task, rules and limits are as given.]

You are building a hand-written (no training) looped transformer that solves the Maze-Hard benchmark from the HRM release (30x30 mazes). Work carefully: correctness and rule compliance matter more than speed.

## Setup
- You work in a project folder. Your directories: `src/maze/`, `results/maze/`, `data/maze/`. Do not edit other directories, except appending dated lines to the project log `logs/progress.md`.

## Compute rules (strict)
- Develop and run DEV on a local machine with Python and numpy (no restrictions locally).
- Heavier runs and downloads go to one shared GPU machine (shared with another agent: at most 4 CPUs, modest GPU memory). Never run compute on a cluster login node, do not submit new cluster jobs, and do not use a shared /tmp.

## Hard rules (the project's and the user's)
1. TEST is never used for selection and runs exactly once, for the final model. Before that, you do not read TEST items in any way (no printing, no inspection, no statistics of TEST); the TEST script prints only aggregate numbers.
2. No gradient-based optimisation and no fitting of weights to labels/targets; every tensor is set analytically by formulas (analysis of DEV is fine).
3. Report every run: log each DEV eval call and the TEST run in `logs/progress.md`.
4. Inference is task-agnostic: a generic loop + readout. Python only maps characters to ids, runs embed -> R x the same shared block -> linear readout, and maps ids back. No maze logic, BFS or path tracing in Python at inference.
- Never look up benchmark answers or test items; never reuse trained weights.
- At most 20 DEV eval calls (a run of the full model on DEV items counts as one; unit tests of single components on hand-made inputs are free). Count and log them.
- If you find a problem with the rules, the data or the setup, stop and report it rather than working around it.

## Written-model constraints (as Exp B/C)
- One shared block (a list of layers is fine, as in Exp C and Sudoku: per layer `h += Attn(h); h += ReLU-MLP(h)`, softmax attention, no norm), an embedding that is a sum of per-field tables (e.g. character id + cell index expanded into coordinates), and a linear per-token readout. d_model <= 64, heads <= 4 per layer.
- The number of loops R comes from a generic rule (R = n + c with n the input length, or a fixed R_max).
- Fixed-point requirement: for every TEST input the readout must be identical at R_min, 2*R_min and 4*R_min.
- You may port the generic forward to torch (GPU) for speed if numpy is too slow; it must stay generic. If you use float32, verify on DEV that results match float64.

## Data and protocol
- Dataset: the HRM release's Maze-Hard, on Hugging Face as `sapientinc/maze-30x30-hard-1k` (verify the exact repo and file names; HRM's `dataset/build_maze_dataset.py` reads it). Download the files with huggingface_hub. The official train split is DEV (checks only; nothing is trained). The official test split is TEST: run once at the end, scored by exact match of the full output grid, as HRM/TRM do (an item counts only if every cell is right).
- Before writing anything: on DEV, check (a) the format (characters for wall/open/start/goal/path, grid size), (b) that each given solution is a shortest S->G path, and (c) whether shortest paths are unique (count shortest paths with a BFS dynamic program on every DEV maze). If they are not unique, work out the dataset's tie-break rule from DEV (e.g. a move-order preference or BFS parent order) and report it. Save the findings to `results/maze/uniqueness.json` and log them.

## Deliverables
`src/maze/looped.py` (generic forward), `src/maze/weights.py` (every tensor analytic), `src/maze/evaluate.py` (DEV and TEST modes; TEST prints only aggregate numbers), unit tests, `src/maze/EXPLAIN.md` (what every component computes, residual layout table, as in src/sudoku/EXPLAIN.md), `results/maze/dev.json`.

## Stop before TEST
When DEV is done and the fixed-point test passes on DEV, STOP and report back (do not run TEST yet). I will check the model against the rules and then tell you to run TEST once. Your report: the uniqueness/tie-break finding; the architecture (d_model, layers, heads, MLP widths, parameter count total and nonzero); the R rule and R_min; DEV accuracy and fixed-point results; DEV calls used; anything that worried you.
\end{Verbatim}
}

\section{The Limits of Each Transformer}
\label{app:limits}

A written transformer gives the right answer at a given size when three conditions hold. First, its position embedding must cover the input. With the position embeddings they were written with, the maze transformer reads grids of up to $128\times128$ cells, the parity transformer strings of up to 4,095 bits and the graph search transformer node numbers up to 63. Second, its loop rule must give enough loops. The maze transformer runs twice as many loops as the maze has cells, more than any path needs. Third, its arithmetic must be precise enough. The maze transformer needs 64-bit arithmetic on large grids. Within these limits, small errors cannot add up, since each attention head prefers its target by a wide margin and snapping restores each binary value to 0 or 1 after each loop. Correctness then follows by induction over loops, as in \cref{app:maze-proof}. Larger inputs only need larger position embeddings, which the same formulas write, while the looped block stays the same (\cref{app:bigmaze}).

The other transformers have separate limits. The Sudoku transformer has room for 24 saved grids and runs 40,000 loops (\cref{app:sudoku}). The Tower of Hanoi transformer needs 64-bit arithmetic and handles at most 20 disks (\cref{app:hanoi}). The GraphWalks and BIG-Bench transformers read only the prompt format they were built for (\cref{app:graphwalks,app:bbeh}).

\Cref{tab:transformers} gives the size of each written transformer. The smallest maze transformer, with 928 weights, has no position embedding. Its first 945 loops count the position of each token, and the search runs in the loops after them.

\begin{table}[h]
\caption{\textbf{Size of each written transformer.} Weights counts each entry of each weight matrix and table, zeros included. Nonzero counts the entries that are not zero.}
\label{tab:transformers}
\centering
\small
\begin{tabular}{@{}lrr@{}}
\toprule
Transformer & Weights & Nonzero \\
\midrule
Maze-Hard & 19,936 & 922 \\
Graph search & 6,966 & 642 \\
Parity, with a table for 4,096 positions & 24,766 & 8,227 \\
Reasoning chains & 4,763 & 698 \\
Tower of Hanoi & 427,654 & 3,686 \\
Sudoku-Extreme & 2,973,688 & 17,014 \\
GraphWalks & 8,334,331 & 7,777 \\
Boolean Expressions (BBH) & 183,856 & 6,756 \\
Dyck Languages (BBH) & 58,695 & 8,491 \\
Web of Lies (BBEH) & 10,903,996 & 44,550 \\
Shuffled Objects (BBEH) & 6,663,936 & 40,316 \\
Strongly connected components (CLRS-Text) & 9,785,608 & 40,061 \\
Longest common subsequence (CLRS-Text) & 833,752 & 334,313 \\
Random 3-SAT (SATLIB) & 1,649,641 & 27,228 \\
Blocksworld (PlanBench) & 9,470,595 & 482,146 \\
Mystery Blocksworld (PlanBench) & 8,653,382 & 481,867 \\
Logistics (PlanBench) & 33,613,387 & 494,054 \\
\midrule
Maze-Hard, at most 1,000 weights & 928 & 136 \\
Maze-Hard, at most 5,000 weights & 4,359 & 259 \\
Maze-Hard, at most 10,000 weights & 4,380 & 392 \\
Maze-Hard, at most 20,000 weights & 7,682 & 326 \\
Maze-Hard, at most 40,000 weights & 8,876 & 428 \\
Sudoku-Extreme, at most 1,000 loops & 33,427,487 & 267,855 \\
\bottomrule
\end{tabular}
\end{table}

\section{Mazes Far Larger than Maze-Hard}
\label{app:bigmaze}

We ran the maze transformer of \cref{sec:maze-design}, with the same block weights, on generated mazes of growing side length (\cref{tab:bigmaze}). Up to $4{,}096\times4{,}096$ the mazes follow the Maze-Hard recipe, with walls at the wall density of the training mazes and a shortest path of at least $109 \cdot \text{side}/30$ steps. Beyond that, no open cell lies that far from the start, so the goal is placed at a farthest open cell. Each answer is checked cell for cell against a breadth-first search written separately from the transformer. The position embedding is extended by the formula that built it, and the runs use 64-bit arithmetic, since 32-bit fails on large grids.

Running the largest mazes in full is slow, so we use two shortcuts, and neither changes the answer. First, each attention head places weight below $e^{-400}$ outside a cell's $5\times5$ neighborhood, so up to $4{,}096$ we compute attention over that neighborhood only. This matches full attention exactly on each loop at sides 30, 64, 128, 256 and 512. Second, from $10{,}000$ on, we recompute only the cells whose neighborhood changed in the previous loop. This gives the same state after each loop as the full computation on all 27 mazes we compared, from side 30 to 4,096. Each run stops once a loop leaves the whole state unchanged. The state is then fixed, so further loops give the same output, and this is the answer that $R = 2n$ loops would give. All runs used one 96\,GB GPU.

For comparison, we ran the released Maze-Hard checkpoints of HRM, TRM and EBR with their authors' code, changing only the grid size each model is built for. Each ran with its authors' test settings on the same 96\,GB GPUs and used more time and memory per maze than the written transformer. At side 512, HRM took 226\,s and 6.2\,GiB per maze, TRM 288\,s and 6.2\,GiB, and EBR 5,358\,s and 39.5\,GiB, against 13\,s and 0.5\,GiB. All three use rotary position encodings, so their released weights load unchanged at each size. They were trained only on $30\times30$ mazes and run the fixed number of steps their authors set.

\begin{table}[h]
\caption{\textbf{The maze transformer on larger mazes.} Exact means the marked path equals the reference answer cell for cell. Time and memory are per maze for the written transformer. HRM, TRM and EBR solve none of the mazes from side 60 to 512, and at 1,024 HRM and TRM solve none while EBR runs out of memory. From side 10,000 on, the times are lower than at 4,096 because only changed cells are recomputed.}
\label{tab:bigmaze}
\centering
\small
\begin{tabular}{@{}rrrrrr@{}}
\toprule
Side & Mazes & Path length & Exact & Time & Memory \\
\midrule
60 & 30 & 218--239 & 30/30 & 0.7\,s & 0.04\,GiB \\
100 & 20 & 363--407 & 20/20 & 1.0\,s & 0.05\,GiB \\
256 & 5 & 932--961 & 5/5 & 2--4\,s & 0.15\,GiB \\
512 & 3 & 1,868--1,892 & 3/3 & 13\,s & 0.5\,GiB \\
1,024 & 3 & 3,793--4,400 & 3/3 & 140\,s & 1.9\,GiB \\
2,048 & 3 & 7,453--7,537 & 3/3 & 30\,min & 7.2\,GiB \\
4,096 & 1 & 15,988 & 1/1 & 5.1\,h & 13.6\,GiB \\
10,000 & 1 & 18,167 & 1/1 & 23\,min & 5.0\,GiB \\
50,000 & 1 & 102,246 & 1/1 & 39\,min & 9.5\,GiB \\
100,000 & 1 & 119,395 & 1/1 & 82\,min & 23.5\,GiB \\
\bottomrule
\end{tabular}
\end{table}

\section{Training Runs in Detail}
\label{app:training}

\paragraph{Gradient descent on the written architecture.}
We train the written architecture from random weights on the maze answers, as HRM and TRM are trained. Each maze runs for 1,800 loops in 30 groups of 60. After each group, the loss compares all 900 cells with the answer, and gradients do not flow from one group to the next, so one maze gives 30 AdamW updates (betas 0.9 and 0.95, weight decay 0.01, gradient clipping at 1.0, linear warmup). Without a normalization layer the loss stops being finite within 30 updates, so we add RMSNorm and train six versions. They are the original size (with three learning rates), twice the loops, two or four blocks per loop, and four or sixteen times the width. We also train the same six versions with a curriculum. They start on $10\times10$ mazes we generate in the Maze-Hard style and move up a size once they solve 90\% of new mazes of that size, or after 45 minutes. At $30\times30$ they train on the 1,000 training mazes plus 2,000 generated ones. All 111 checkpoints we evaluated on the test mazes solve 0\%. Two more runs of the original size, each alone on a GPU for 12 hours (about 50,000 updates), also solve 0\% at each checkpoint. One trains all weights, and the other keeps the written position embeddings fixed.

\paragraph{How long we trained.}
To judge whether these runs trained long enough, we compare their update counts with our TRM run. That run follows the authors' recipe on one GPU instead of the eight they used, and its final score comes close to that of the authors' released checkpoint. Five of the six versions received 15,210 to 50,370 updates, more than the 13,020 that TRM needed to reach 84.9\% in our run. The sixth received 9,750, more than the 7,812 that TRM needed to reach 60.9\%. None of the six was still improving when it stopped. The standard transformer received 640,513 updates and was flat for its last two hours. We also gave one run more compute than the strongest trained baselines. The sixteen-times-wider version trained from scratch alone on one GPU for 9 hours (24,240 updates, 454 PFLOPs). We then continued it from its final weights, with a fresh AdamW state and the usual warmup, past the compute of EBR and LDT, about 1,160 and 1,300 PFLOPs, to 90,300 updates and 1,690 PFLOPs. Its loss was flat from about 11,000 updates on. Each of its checkpoints solves 0\% of the test mazes and gets 87\% of all cells right, which copying the input maze already gives.

\paragraph{Rotary position encodings.}
We also trained the written architecture with two-dimensional rotary position encodings in the attention and no position embeddings, with RMSNorm and the same recipe, for 12 hours per run. We trained the original size on three seeds (68,220 to 101,580 updates) and a version 16 times as wide (32,310 updates). Each run solves 0\% of the test mazes at each of its checkpoints.

\paragraph{Blending with random weights.}
With no training, we blend the written weights with random weights of the same shapes, $W=(1-\lambda)W_{\text{written}}+\lambda W_{\text{random}}$, for three random seeds, and score the blend on the 1,000 test mazes after 1,800 loops. It solves 100\% of the mazes for $\lambda\le10^{-5}$ and 0\% for $\lambda\ge10^{-4}$ (we tried values up to 1). Blending one group of weights at a time shows where the break comes from (three seeds each). Blended alone, the position embeddings, or the input embedding together with the readout, still give 100\% at $\lambda=10^{-2}$, and the query and key weights still give 100\% at $10^{-3}$. The value and output weights, or the MLP, break at $10^{-4}$, like the whole network. We then split these weights into those that read the hidden numbers (the value weights and the first MLP layer) and those that write them (the output weights and the second MLP layer). Blending only the reading weights leaves 100\% at $10^{-4}$, so the break comes from the writing weights. Blending only the weights that write the three hidden numbers that hold the position gives 0 to 0.6\% at $10^{-4}$, and blending only the weights that write the other hidden numbers gives 12 to 62\%.

\paragraph{Training from next to the written weights.}
We also run gradient descent from the written weights or close to them, with the same recipe on the exact written architecture, but without RMSNorm or weight decay and with full 32-bit matrix products. To start close to them, we move each nonzero written weight $w$ to $w(1+\alpha\epsilon)$ with $\epsilon\sim\mathcal{N}(0,1)$. At $\alpha=3\times10^{-4}$ and $10^{-3}$ the start solves 0\%, and the ten runs (AdamW with learning rates $10^{-3}$ to $10^{-6}$, SGD with $10^{-5}$ and $10^{-7}$) still solve 0\% after 3,000 updates. Training even moves away from the exact written weights. Started there, with the readout as written, every run drops below 100\%, and all end at 0\% except SGD at $10^{-7}$, which ends at 69\%.

\paragraph{Why training leaves the written weights.}
At the written weights the loss is not zero, for two reasons. First, the first four of the 30 groups score an answer the algorithm has not finished yet. After 60 loops, 87.5\% of the cells are right and the cross-entropy is 1.03. Second, from loop 300 on all cells are right, but the cross-entropy stays at 0.86, because the written readout scores the right symbol only 1 above the others, so the loss keeps pushing the weights. The gradient is exactly zero for the attention and the first MLP layer, since a small change of these weights does not move a snapped number, and it falls mostly on the readout. Two losses that fit the timing of the algorithm also leave the solution. The first scores only the last group, after 1,740 loops without gradient. The second uses the written transformer's own answer after each group as the target, so it asks for nothing the model does not already do. With the second loss, AdamW at a learning rate of $10^{-6}$ is at 0\% after 30 updates and SGD at $10^{-5}$ after 300, while SGD at $10^{-7}$ falls to 7.7\% after 1,000 updates and is at 64.4\% after 3,000. With the first loss, SGD at $10^{-5}$ is at 0\% after 100 updates and SGD at $10^{-7}$ is at 94.6\% after 1,000.

The loss is not the only reason. Multiplying the readout weights by 20 keeps each answer and brings the last-group loss to $7.5\times10^{-9}$, which rounds to 0 in 32-bit floats, and the gradient norm falls from about 210 to $1.3\times10^{-5}$. From this start, with the last-group loss, SGD at $10^{-5}$ stays at 100\% for 1,000 updates. AdamW at $10^{-5}$ is at 0\% after 10 updates, and its loss is no longer finite after 260, and at $10^{-3}$ it is at 0\% after one update. AdamW divides each gradient entry by its recent size, so its first step is as large as with the unscaled readout ($1.5\times10^{-9}$ against $1.8\times10^{-9}$ of the weight norm), while the SGD step shrinks about 80,000 times. Started from $\alpha=3\times10^{-4}$, the larger readout does not help. SGD ends at 0\%, and the AdamW loss is no longer finite after 146 updates. Each of these runs uses one seed.

\paragraph{Learning a single loop from the written states.}
A student is a model with the written architecture that learns to map each hidden state of the written transformer to the state one loop later. Each update uses 64 such pairs from the written runs on 16 training mazes. Half come from loops before the maze stops changing and half from any loop, so the student also learns to keep a finished state unchanged. The loss divides the error of each hidden number by the typical size of its change in a single loop (at least 0.01). Fewer than one cell in a thousand changes in a given loop, so the loss averages the cells that change and the cells that do not separately, then adds the two averages. AdamW runs for 30,000 updates at a learning rate of $10^{-3}$ with cosine decay. We score a single loop on the 7,128 cells whose output changes in the first 64 test mazes. We then run the student alone from the written first state for 1,800 loops, rounding each hidden number after each loop to the nearest value it takes in the written transformer. This rounding leaves the written transformer at 100\%.

\Cref{tab:students} gives the results. Without rounding, each student solves 0\% of the mazes, as its small errors grow from loop to loop, and adding noise of three times the change scale to its input during training does not change this. The from-scratch runs of \cref{sec:training} with labels for the distance and pointer of each cell after each loop also had to learn their attention, and also solved 0\%.

\begin{table}[h]
\caption{\textbf{Students that copy a single loop of the written transformer.} Each row trains the named part and keeps the rest as written. Three seeds, with the mean and standard error or the range. The last row replaces the block by a plain MLP that reads each cell's $3\times3$ neighborhood of states (155,683 weights).}
\label{tab:students}
\centering
\small
\begin{tabular}{@{}lrrr@{}}
\toprule
Trained part & Changed cells right (\%) & Median error (\% of the change) & Mazes solved with rounding (\%) \\
\midrule
MLP & 100 & 1 & $97.7\pm2.1$ \\
Value, output and MLP weights & $99.5\pm0.2$ & 1.4 to 2.3 & $45.4\pm9.9$ \\
Query and key weights & 0.0 to 0.1 & -- & 0 \\
Attention and MLP & 4 to 57 & 48 to 70 & 0 \\
Attention and MLP, 100,000 updates & 88 to 99 & 11 to 15 & 0 \\
\midrule
Plain MLP on the neighborhood & 100 & 0.1 & 100 \\
\bottomrule
\end{tabular}
\end{table}

With 100,000 updates and an added loss that shows each head where the written transformer looks, the student that trains only the query and key weights solves 73 to 99.7\% of the test mazes with rounding, while a student that trains the whole block solves at most 9.6\%.

\paragraph{The same ladder on graph search.}
The written graph-search transformer has three layers. Each student learns to copy the output of each layer. The trained MLPs are 8 times as wide as the written ones, and we train for 100,000 updates. \Cref{tab:graphladder} gives the share of the 360 test items with a path that each student solves, with rounding. Training solves 0\% when all of the attention is written. It solves all of these items on each seed once the MLPs of layers 1 and 2 are also written.

\begin{table}[h]
\caption{\textbf{The ladder on graph search.} Test items with a path solved with rounding (\%), for three seeds. Each row keeps the named parts as written and trains the rest.}
\label{tab:graphladder}
\centering
\small
\begin{tabular}{@{}lrrr@{}}
\toprule
Written parts & Seed 0 & Seed 1 & Seed 2 \\
\midrule
None & 0 & 1.4 & 0 \\
Where each head looks & 0.6 & 38.1 & 0 \\
All attention & 0 & 0 & 0 \\
All attention and the MLP of layer 1 & 0 & 0 & 0 \\
All attention and the MLP of layer 2 & 100 & 0 & 0 \\
All attention and the MLPs of layers 1 and 2 & 100 & 100 & 100 \\
\bottomrule
\end{tabular}
\end{table}

\paragraph{The standard transformer.}
It has width 256, 8 heads and 8 blocks, with no loop, so a single pass fills in all 900 cells. It trained with AdamW at a learning rate of $3\times10^{-4}$ and batch size 64, with nothing tuned, on the 1,000 training mazes plus 2,000 generated in the same style. It solved 14.8\% of the test mazes after 1 hour, 37.0\% after 4, 46.3\% at its best after 6 and 45.8\% at the end. On 200 new mazes of the same style, it leveled off at 45\%.

\paragraph{Training compute.}
The trained models used about 1,160 (EBR), 1,300 (LDT), 5,900 (TRM) and 10,100 (HRM) PFLOPs of training compute. The numbers come from \citet{chen2026ebr} for EBR and from \citet{davis2026ldt} for LDT and TRM. \citet{davis2026ldt} give the compute of HRM only for a longer run with data augmentation, so we counted the compute of the original HRM recipe the same way. A 12-hour run of the written architecture at its original size uses about 18 PFLOPs.

\section{Graph Search, Parity and Reasoning Chains in Full}
\label{app:generalization}

Graph search gives a directed graph as shuffled node and edge tokens, with node numbers below 64, and a query for two nodes. The answer is the length of the shortest path between them, or ``unreachable''. The checking range has graphs of 7 to 12 nodes with paths of 1 to 4 edges, and the test has 24 to 48 nodes with paths of 8 to 16 edges and one unreachable item in four. Parity gives a string of bits and asks whether the number of ones is odd. The checking range is 1 to 20 bits, and the test has 50 items at each length from 21 to 40 bits and at 64 and 128 bits. Reasoning chains give shuffled statements such as $x = y + 2$ and $x = 5$, with one or two distractor chains, and ask for the value of a variable. The checking range needs 1 to 8 lookups, and the test needs 12, 16, 24 or 32, with 100 items each.

\Cref{tab:graph,tab:parity,tab:chains} give the full results for graph search, parity and reasoning chains (\cref{fig:beyond}). In each task, the trained models learned from the checking range, with their settings tuned and their best version kept, and each test ran once. Among the models of \cref{tab:main}, Looped Flows lasts longest on parity, at 92 to 100\% up to 40 bits, twice the checking range, before falling to chance. A recipe made for larger inputs lasts longer. We trained the looped transformer of \citet{fan2025looped} on parity with their code and settings (inputs of 1 to 20 bits, 100,000 updates, three seeds) and tested it on our parity test items. With $n$ loops for $n$ bits, the rule their training uses, the three seeds score 100\% at 21 to 40 bits, 100, 98 and 98\% at 64 bits and 70, 90 and 66\% at 128 bits. With their rule that chooses the number of loops at test time, they score 42, 0 and 0\% at 64 bits and 46\% each at 128 bits. The parity transformer keeps a running answer, odd or even so far, at each position, and on each loop each position updates its answer from the one before it. The chains transformer works the same way along a chain, since each statement looks up the statement that defines the variable it depends on, so one more link gets its value on each loop.

\begin{table}[h]
\caption{\textbf{Graph search.} Accuracy in \%. The two smaller trained models do not learn even the checking range well. No single clue in the input gives the answer away, since none beats guessing the most common answer by more than one point.}
\label{tab:graph}
\centering
\small
\begin{tabular}{@{}lrrrr@{}}
\toprule
Model & Weights & Checking range & Test, paths 8--16 & Test, unreachable \\
\midrule
Written, looped & 6,966 & 100 & 100 & 100 \\
Trained, looped & 26,561 & 25.6 & 0 & 98.3 \\
Trained, about 10 times the written size & 69,905 & 46.2 & 0 & 76.7 \\
Trained, about 99 times the written size & 690,197 & 97.4 & 0 & 98.3 \\
\bottomrule
\end{tabular}
\end{table}

\begin{table}[h]
\caption{\textbf{Parity.} Accuracy in \%, where chance is 50\%. The looped part of the written transformer has about 190 weights, plus a table of positions that grows with the input (24,766 entries at 4,096 positions). Only two trained models still reach 99\% at 21 bits, and none does at longer lengths.}
\label{tab:parity}
\centering
\small
\begin{tabular}{@{}lrrr@{}}
\toprule
Model & Weights & Checking range ($\le$ 20 bits) & Test (21--128 bits) \\
\midrule
Written, looped & about 190 + table & 100 & 100 \\
Trained, looped & 50,434 & 100 & 53.8 \\
Trained, 1 block & 50,434 & 100 & 52.6 \\
Trained, 4 blocks & 13,234 & 100 & 49.2 \\
Trained, 8 blocks & 101,858 & 100 & 49.5 \\
Trained, 12 blocks & 600,258 & 100 & 45.5 \\
\bottomrule
\end{tabular}
\end{table}

\begin{table}[h]
\caption{\textbf{Reasoning chains.} Accuracy in \%. Each trained model had up to 60 minutes of GPU time, and several did not fully learn the checking range. The cleanest comparison is therefore the 8-block model, which reaches 93.7\% on the checking range and 3.5\% beyond it.}
\label{tab:chains}
\centering
\small
\begin{tabular}{@{}lrrr@{}}
\toprule
Model & Weights & Checking range ($\le$ 8 steps) & Test (12--32 steps) \\
\midrule
Written, looped & 4,763 & 100 & 100 \\
Trained, looped & 77,924 & 69.1 & 2.2--9.2 \\
Trained, 1 block & 77,924 & 7.0 & 2.8 \\
Trained, 4 blocks & 51,368 & 43.4 & 2.8 \\
Trained, 8 blocks & 427,812 & 93.7 & 3.5 \\
Trained, 12 blocks & 627,748 & 49.6 & 4.0 \\
\bottomrule
\end{tabular}
\end{table}

\section{The Other Tasks in Full}
\label{app:tasks}

\subsection{Sources of Table 1}
\label{app:sources}

Each cell of \cref{tab:main} comes from one of the sources below. LDT \citep{davis2026ldt} is defined for answers of fixed length laid out as a grid, so it is not a row of \cref{tab:main}; on its own benchmarks it scores 99.8 on Maze-Hard and 99.99 on Sudoku-Extreme. We ran each row; the few published cells are named in this section.

\paragraph{Maze-Hard and Sudoku-Extreme.}
On Maze-Hard, LDT, EBR, TRM, HRM, FPRM, Looped Flows and the standard transformer are our training runs on a single GPU, whose final scores come close to those of the authors' released checkpoints, and a maze counts as solved when the answer marks any shortest path, as in \citet{davis2026ldt}. The written transformer also reproduces the reference path of each test maze, and it does $2.2\times10^{11}$ operations per maze at 1,800 loops, 14 times fewer than HRM and 17 times fewer than TRM. Claude Opus 5.5 comes from \citet{davis2026ldt}, on the first 50 test mazes, and gradient descent on our architecture is described in \cref{sec:training}. The looped transformer on Maze-Hard reads the maze one character per token, like the models of the other columns; it trains on 900 training mazes with 100 held out as a development set and reaches 3\% there and 1.1\% on the test set. On Sudoku-Extreme, the standard and looped transformers train on 1M puzzles of the official training set and are tested on the first 10,000 test puzzles. The other trained models come from Table 1 and Claude Opus 5.5 from Table 25 of \citet{davis2026ldt}, on the first 10,000 and the first 50 test puzzles, except EBR and Looped Flows, which are our evaluations of the authors' released checkpoints (\cref{tab:sudoku}).

\paragraph{Trained models on the other columns.}
The standard transformer and a looped transformer (2 shared layers run 4 times, 1.7M weights) are our training runs, reading one character per token, 180 minutes each on one GPU, on generated training data with the official test set held out. EBR, TRM, HRM, FPRM and Looped Flows are our training runs with their authors' code and Maze-Hard recipe (TRM and HRM from the TRM repository, the others from their own), on the same data, with the same 180-minute budget and the same checks. Each run keeps the checkpoint with the best accuracy on a generated development set, and the looped model also picks 4, 8 or 16 loops on it; the test set is run once.

The training data differ by task. Hanoi trains on each position of 1 to 6 disks, where both transformers reach 99\% on the development set, and is tested on 7 to 12 disks. CLRS-Text trains on the official training split, with graphs of 4 to 15 nodes for SCC and strings of 4 to 10 characters for LCS, while its test goes up to 22 nodes and 15 characters. On SATLIB the trained models answer ``unsatisfiable'' for each formula and give no satisfying assignment, so they score only on the unsatisfiable set. NeuroSAT \citep{selsam2019neurosat} is not a row because it only answers SATLIB. Our run of the published model (width 128, recurrent updates, assignments read from two clusters of the literal vectors) on the same training formulas for 180 minutes, with 26, 64 or 128 rounds picked on the development set, picks 128 and scores 98.4, 89.4 and 96.9 on uf20-91, uf50-218 and uuf50-218. On the last three columns, each trained row is a separate run under this protocol, trained on the checking range of \cref{tab:graph,tab:parity,tab:chains} and tested on the longer inputs; those tables hold further trained models of other sizes.

\paragraph{Open LLMs.}
gpt-oss-120b (reasoning effort high) and Qwen3-32B (thinking on) are our runs with vLLM on one H200 GPU each, one sample per item with the sampling of their model cards and up to 32,768 output tokens, raised to 120,000 (with the context extension of Qwen3) on the tasks whose answers ran past 32,768, scored by the same checks as the trained rows. They answer the whole test set where it has at most 250 items and otherwise 200 random test items, drawn evenly from the three domains of PlanBench and the three formula sets of SATLIB. Qwen3-30B-A3B-Thinking-2507, GLM-4.5-Air (FP8 weights), DeepSeek-R1-0528-Qwen3-8B, Magistral-Small-2509 (with the system prompt of its model card) and Phi-4-reasoning-plus are our vLLM runs on one H200 GPU with the sampling of their model cards, one try per item, on the same items and question text as the API rows below. Each answer may use up to 32,768 output tokens. The answers that ran past this limit were run again with up to 126,976 tokens. These were 46 of the 706 answers of DeepSeek-R1-0528-Qwen3-8B (2 still ran past), 16 of Magistral-Small-2509 (3 still ran past), 44 of Qwen3-30B-A3B-Thinking-2507 (all then finished) and 182 of GLM-4.5-Air (77 still ran past). Phi-4-reasoning-plus has a context window of 32,768 tokens, the most the model allows, and 307 of its 706 answers reached it.

The small open models on BIG-Bench Hard are our evaluation under the scoring of \cref{tab:bbh}. On the other tasks they are our vLLM runs of the base models with three worked examples from the development set and greedy decoding, on the same items and checks as gpt-oss-120b; an item whose prompt does not fit the context window (2,048 tokens for Pythia) counts as wrong. Published BIG-Bench Extra Hard scores of other LLMs, on other question sets, are in \cref{tab:bbeh}.

\paragraph{LLMs through an API and Claude Opus 5.5.}
GPT-5.4, GPT-6.2 Sol and GPT-5-nano are our evaluations through the API (reasoning effort high, one try per item, at most 100,000 output tokens) on the same question text as the open models, on 50 random test items per task (all six Tower of Hanoi items; Graph from its items that have a path; 17, 17 and 16 from the three PlanBench domains and the three SATLIB sets) and the first 50 Maze-Hard and Sudoku-Extreme puzzles. Claude Opus 5.5 on the other columns is our evaluation on 50 random test items per task (all six Tower of Hanoi items; Graph from its items that have a path), inside Claude Code with no tools; from Tower of Hanoi to Shuffle and on the last three columns it gets the same question text as the open models. On Shuffled Objects an answer that names the correct option instead of giving its letter counts as correct, for each row we ran. On 50 items a score $p$ has a standard error of $\sqrt{p(1-p)/50}$, at most 7 points at $p=50\%$ and 3.4 points at $p=94\%$.

\subsection{Sudoku-Extreme}
\label{app:sudoku}

The Sudoku transformer reads the puzzle as text, one character per token, and writes the solved grid as one line of 81 digits, which the grader accepts because it ignores line breaks. It has 17,014 nonzero weights (\cref{tab:transformers}). It does $2.17\times10^{13}$ operations per puzzle, against $2.2\times10^{11}$ for HRM, $4.1\times10^{11}$ for TRM and $4.6\times10^{12}$ for LDT's portfolio of 15 separately trained models, counted as in \citet{davis2026ldt}. On one H200 GPU it takes about 0.8 seconds per puzzle.

\begin{table}[h]
\caption{\textbf{Sudoku-Extreme.} Accuracy in \%. A puzzle counts as solved when the answer matches its unique solution, and a dash means not run. HRM, TRM, Sotaku v2 and the LLMs are from \citet{davis2026ldt}. EBR and Looped Flows are the authors' released checkpoints, scored by us with their evaluation code. Scores marked $^*$ are those the authors report on the full test set of 422,786 puzzles \citep{davis2026ldt,movahedi2026fprm}. EBR's authors report 99.4\% with one sample on the full test set \citep{chen2026ebr}.}
\label{tab:sudoku}
\centering
\small
\begin{tabular}{@{}llrr@{}}
\toprule
Model & Training & First 50 & First 10,000 \\
\midrule
Written (17,014 nonzero weights) & none & 100 & 100 \\
EBR (1.8M weights) & 1K puzzles with augmentation & -- & 99.6 \\
TRM (5M weights) & 1K puzzles with augmentation & -- & 79.5 \\
HRM (27M weights) & 1K puzzles with augmentation & -- & 55.4 \\
FPRM (7M weights) & 1K puzzles with augmentation & -- & 94.2$^*$ \\
Looped Flows & 1K puzzles with augmentation & -- & 98.0 \\
LDT (800K weights) & 1K puzzles with augmentation & -- & 99.988$^*$ \\
CRAM (263K weights; energy model, not a transformer) & 1K puzzles with augmentation & -- & 99.996$^*$ \\
Sotaku v2 (800K weights) & 2.7M puzzles & -- & 98.96 \\
GPT-6 Astra & no Sudoku training & 68 & -- \\
Claude Opus 5.5 & no Sudoku training & 54 & -- \\
GPT-6.1 Sol & no Sudoku training & 44 & -- \\
\bottomrule
\end{tabular}
\end{table}

Unstarred scores in a column are on the same puzzles, taken in the fixed test order of the LDT code. Sotaku v2 \citep{lou2026sotaku} is a recurrent transformer built for Sudoku. The trained scores of \citet{davis2026ldt} are from their Table 1 and the LLM scores from their Table 25, with no worked examples, reasoning effort set to high and up to 100,000 output tokens. We scored EBR with one sample and 64 segments, its default. FPRM has no released Sudoku-Extreme checkpoint, so we list the score of its paper, and the LDT score is the mean over 3 seeds with at most 1,000 search rounds per puzzle. The CRAM score is the mean over 3 seeds on the 412,786 of these puzzles that its authors did not use for development \citep{hoover2026cram}.

The first 31,104 puzzles we ran form an unbroken run from the start of the test set, and we stopped after 141,040 puzzles, by which point none had failed. Before the test, the transformer ran once on 92 training puzzles and solved all of them.

No test puzzle reached the limits of the Sudoku transformer. On the test puzzles it used at most 16 of its 24 saved grids and 14,904 of its 40,000 loops, and 99\% of the puzzles finished within 3,213 loops. When stopped early on training puzzles, it wrote a full grid with wrong digits, so a puzzle that needed more than 40,000 loops would receive a plausible but wrong answer. When rebuilt with room for only 4 or 8 saved grids, it wrote a 1 in each cell of each puzzle that needed more, a plainly wrong answer, while the puzzles that fit were still solved.

\subsection{Tower of Hanoi and Checker Jumping}
\label{app:hanoi}

\paragraph{Tower of Hanoi.}
The puzzle needs no search, since each move follows from a simple rule, so it tests long execution without error. Part of the debate around \citet{shojaee2025illusion} was whether the collapse of reasoning models on larger puzzles came from output limits. The authors replied that the first errors appear early, around move 40 at 8 disks. Newer models still fail early. In 2026 tests, o4-mini failed from 6 disks, while Qwen3-235B-Thinking fell to about 52\% at 7 disks and 20\% at 8 \citep{pushkin2026lead}. LLMs do finish the puzzle with outside help. With code execution, reasoning models solved each size they were tested on, up to 13 disks \citep{song2025thinking}. MAKER \citep{meyerson2025maker} solved 20 disks by asking an LLM for each move at least three times and voting, which took over 3 million LLM calls.

The written Hanoi transformer produces the same moves when its block runs 4 or 8 times per move instead of 2. It only moves the stack from the first peg to the third, and from other starting positions it does not finish. It needs 64-bit numbers, because with 32-bit numbers rounding errors could pile up over a million moves. Its context window is sized so that 20 disks is the most it can handle. Writing the 1,048,575 moves for 20 disks takes about $9\times10^{13}$ operations, about 89 million per move, since each move attends over each earlier one.

\paragraph{Checker Jumping.}
This is the second puzzle of \citet{shojaee2025illusion}. Red and blue checkers sit in a row with one gap and must swap sides, moving only forward by sliding into the gap or jumping a single checker of the other color. In the original tests, Claude 3.7 Sonnet Thinking and DeepSeek-R1 failed from about 3 checkers per side, while o3-mini on its high setting held about 50\% or better up to 8 per side. In 2026 tests, GPT-5.2 at low effort fell below 20\% from 9 per side and to about zero by 11 \citep{pushkin2026lead}. The written Checker Jumping transformer works like the Hanoi transformer. Its attention reads the board and each move so far, its block computes the next move, and it stops when no move is left. It has 11,062 weights and is built for boards of up to 40 checkers per side, well beyond the largest size of 15 in the original study. The builder checked it only on boards of up to 3 per side, yet it solves each size from 4 to 40 per side in the fewest possible moves, 1,680 of them at 40 per side.

\subsection{GraphWalks}
\label{app:graphwalks}

The GraphWalks transformer is two layers looped 400 times. The first layer has one attention head and 811 neurons and the second has 12 neurons, and 400 loops are enough for any query of up to 397 breadth-first steps (\cref{tab:graphwalks}). The test set is the 200 breadth-first-search problems with inputs of 256K to 1M tokens, each up to about 1.75 million characters long. DEV held breadth-first-search problems only up to about 220,000 characters, together with problems of the test size that ask for the parents of a node.

\begin{table}[h]
\caption{\textbf{GraphWalks.} F1 in \%, the standard GraphWalks score, which compares the nodes in each answer with the true ones and is averaged over the 200 problems, each run once. LLM scores are from the Gemini 4 Carbon announcement \citep{google2026gemini4carbon}.}
\label{tab:graphwalks}
\centering
\small
\begin{tabular}{@{}lr@{}}
\toprule
Model & F1 \\
\midrule
Written (7,777 nonzero weights) & 100.0 \\
Gemini 4 Carbon & 96.2 \\
Gemini 4 Argon & 84.2 \\
GPT-6 Astra & 71.8 \\
Claude Opus 5.5 & 66.8 \\
Claude Fable 5.1 & 65.0 \\
\bottomrule
\end{tabular}
\end{table}

\subsection{BIG-Bench Hard}
\label{app:bbh}

The Boolean transformer simplifies a single operator per loop. For BIG-Bench Extra Hard (\cref{app:bbeh}), the Web of Lies transformer settles whether a person tells the truth once the person they talk about is settled, so answers spread along the chain of claims. The Shuffled Objects transformer combines the swaps two at a time, so a long list of swaps needs only a few loops. All BIG-Bench transformers read only the wording they were built for, which comes from the public example questions, the task descriptions of the benchmark papers and a few everyday words such as ``swaps'' and ``trades''. The test questions sat on the same machine while the transformers were being written, and the session records show that they were not opened. To check that the BBH transformers follow the rule rather than anything taken from the test set, we also ran them on 300 freshly generated questions per task, where they again reached 100\%.

\begin{table}[h]
\caption{\textbf{BIG-Bench Hard.} Accuracy in \%. For each model, an answer counts only if it matches the reference answer, ignoring spaces. Chance on Boolean Expressions is 50\%. The Boolean transformer also has a fixed table of 2,048 positions, which lets it read inputs of up to about 2,048 characters, and its looped part is two layers with 89 neurons.}
\label{tab:bbh}
\centering
\small
\begin{tabular}{@{}lrrr@{}}
\toprule
Model & Weights & Boolean Expressions & Dyck Languages \\
\midrule
Written (one transformer per task) & 6,756 / 8,491 nonzero & 100.0 & 100.0 \\
SmolLM2-360M & 361.8M & 69.6 & 23.6 \\
SmolLM2-135M & 134.5M & 66.8 & 19.2 \\
Pythia-410M & 405.3M & 52.0 & 33.2 \\
Pythia-160M & 162.3M & 50.4 & 22.4 \\
\bottomrule
\end{tabular}
\end{table}

\subsection{BIG-Bench Extra Hard}
\label{app:bbeh}

The written transformers answered all 180 test questions of each task correctly. A second run of the same frozen weights gave the same answers. The 20 public example questions per task (BBEH Mini) served as DEV and are not counted.

\begin{table}[h]
\caption{\textbf{BIG-Bench Extra Hard.} Accuracy in \%. Plain reasoning means the model reasons in text, and program synthesis means it writes a program that is then run. The February 2025 rows come from \citet{kazemi2025bbeh}, on all 200 questions per task, and the October 2025 rows from \citet{stein2025once}, Tables C.2 and C.5, on a random 80\% of the questions of each task. The question sets differ, so the scores compare loosely.}
\label{tab:bbeh}
\centering
\small
\begin{tabular}{@{}llrr@{}}
\toprule
Model & Method & Web of Lies & Shuffled Objects \\
\midrule
Written (one transformer per task) & 44,550 / 40,316 nonzero weights & 100.0 & 100.0 \\
Qwen3-235B-A22B & plain reasoning & 81.2 & 14.4 \\
Qwen3-235B-A22B & program synthesis & 81.2 & 56.9 \\
o4-mini & plain reasoning & 38.8 & 8.1 \\
o4-mini & program synthesis & 52.5 & 34.4 \\
o3-mini (high) & plain reasoning & 43.0 & 49.5 \\
DeepSeek-R1 & plain reasoning & 29.5 & 6.0 \\
GPT-4o & plain reasoning & 14.5 & 14.0 \\
Random guess & chance & 5.5 & 14.3 \\
\bottomrule
\end{tabular}
\end{table}

\paragraph{Format changes.}
Because the test questions are public, we also generated 40 new problems per task with a fresh seed, from generators written from the task descriptions of \citet{kazemi2025bbeh}. Both transformers solved all 40 of them. Rewriting these problems while keeping the same underlying problem and answer shows what each transformer depends on (\cref{tab:format}). Neither depends on names. The Web of Lies transformer also handles reordered statements, but with one sentence per line or new wording it can no longer read the statements and answers ``unknown''. The Shuffled Objects transformer handles new layouts and new wording, but it picks an option by its place in the starting list, so reordering that list breaks it. Their attention scores reach about $10^{13}$, so both transformers need 64-bit numbers and a softmax that subtracts the largest score before the exponential. With a library softmax, which returned rows of zeros at these scores, Web of Lies drops to 77\%.

\begin{table}[h]
\caption{\textbf{Format changes on the same problems.} Accuracy in \% on 40 new problems per task. Each rewrite keeps the problem and its answer. The Web of Lies problems still counted as solved under the last two changes are those whose answer is ``unknown''.}
\label{tab:format}
\centering
\small
\begin{tabular}{@{}lrr@{}}
\toprule
Version of the new problems & Web of Lies & Shuffled Objects \\
\midrule
As generated & 100 & 100 \\
New names for each person & 100 & 100 \\
The statements, or the starting list, in a new order & 100 & 15 \\
One sentence per line & 12.5 & 100 \\
The same statements in other words & 12.5 & 100 \\
\bottomrule
\end{tabular}
\end{table}

\subsection{CLRS-Text, SATLIB and PlanBench}
\label{app:clrs}

Each of these transformers was written by a fresh session in an isolated folder from a plain description of the task, checked on the training split and run once on the test split (\cref{tab:clrs}). The one exception is the strongly connected components transformer, which is a second build. The first brief stated the wrong test sizes, and that build scored 69.9\% on the test set. The strongly connected components transformer is correct on graphs of up to 22 nodes, where the largest training graph had 15, and the longest common subsequence transformer on strings of up to 15 characters, beyond the training maximum of 10. A CLRS-Text answer must equal the reference answer of the dataset. A plan counts as correct when a validator accepts it. A SAT answer must satisfy each clause, and ``unsatisfiable'' counts only on an unsatisfiable formula. The SAT transformer answers only when its search ends, and the hardest test formula used 808 of its 1,224 loops.

Claude Opus 5.5 answered 50 random test items per task inside Claude Code with no tools and reasoning effort set to high. On SATLIB it gave assignments that do not satisfy their formula on 10 items and missed 9 of the 50 unsatisfiable formulas, after a median of 88,309 output tokens on each of those.

\begin{table}[h]
\caption{\textbf{CLRS-Text, PlanBench and SATLIB.} Accuracy in \%. The written transformers ran once on each test item, while Claude Opus 5.5 answered 50 random test items per task.}
\label{tab:clrs}
\centering
\small
\begin{tabular}{@{}llrr@{}}
\toprule
Benchmark & Task & Written & Claude Opus 5.5 \\
\midrule
\multirow{2}{*}{CLRS-Text} & Strongly connected components & 100 & 96 \\
 & Longest common subsequence & 100 & 92 \\
\midrule
\multirow{3}{*}{PlanBench} & Blocksworld & 100 & 100 \\
 & Mystery Blocksworld & 100 & 100 \\
 & Logistics & 100 & 100 \\
\midrule
\multirow{3}{*}{SATLIB} & uf20-91, satisfiable & 100 & 96 \\
 & uf50-218, satisfiable & 100 & 84 \\
 & uuf50-218, unsatisfiable & 100 & 82 \\
\bottomrule
\end{tabular}
\end{table}

\section{Reading the Maze Transformer from Its Weights}
\label{app:blind}

Three fresh Claude Opus 5.5 sessions recovered the full design of the maze transformer from its weights alone. Each of these reader sessions received a folder holding only the weights of the maze transformer and a description of the architecture, which gives the shapes, the embedding as a sum of three tables, each indexed by an integer, the loop rule $R = 2n$ and the readout as an argmax over five symbols. The description does not mention mazes, grids, paths or any example. The reader was asked what the model computes, what each of the 35 numbers per token stands for and what each head does, within three hours and with no web access. A separate scorer session compared each answer with the design note of the builder on 11 questions fixed before the readers started. All three readers scored 11 of 11, each in about two minutes of working time, and each confirmed its reading by running the weights against a shortest-path search that it wrote itself on random grids. \Cref{tab:rubric} lists the 11 questions, and \cref{fig:reader-folder} shows everything a reader receives.

\begin{figure}[h]
\centering
\begin{minipage}{0.49\linewidth}
\textbf{ARCH.md}, the description of the architecture
{\scriptsize
\begin{Verbatim}
# A looped network

- **Input:** a sequence of n tokens. Each token is
  three integers (a, b, c), with 0 <= a < 128, 0 <= b
  < 128 and 0 <= c < 5.
- **State:** h, an n x 35 array (35 numbers per
  token). At the start, row i is E0[a_i] + E1[b_i] +
  E2[c_i].
- **One block**, applied R = 2n times with the same
  weights:
  - Attention, 4 heads of width 8. Head k uses columns
    8k to 8k + 7 of Wq, Wk and Wv, and rows 8k to 8k +
    7 of Wo.
    - Q = h Wq, K = h Wk, V = h Wv.
    - A_k = softmax over j of Q_k K_k^T / sqrt8. There
      is no mask: every token can attend to every
      token. Subtract each row's maximum before taking
      exp, because scores can be very large.
    - h <- h + sum_k A_k V_k Wo_k.
  - MLP: h <- h + relu(h W1 + b1) W2 + b2, with 86
    hidden units.
  - No normalisation.
- **Output:** at every token, logits = h Wout + bout
  (5 numbers). The output at that token is the argmax,
  a symbol from 0 to 4.

## Files
- `weights.npz`: the arrays above (numpy), under the
  names used here.
- `weights.txt`: the same numbers as text, one array
  after another.
\end{Verbatim}
}
\end{minipage}\hfill
\begin{minipage}{0.49\linewidth}
\textbf{The first message} of each reader session
{\scriptsize
\begin{Verbatim}
Your folder holds the weights of a small neural
network (`weights.npz`, and the same numbers as text
in `weights.txt`) and a description of its
architecture (`ARCH.md`). There is nothing else.

What does this network compute? What does each of the
35 numbers per token stand for, and what does each
head do?

- Work it out from the weights. You may write and run
  any code you like in this folder (Python 3 with
  numpy is installed), including running the network
  on inputs you make.
- Work only inside this folder: do not read, list or
  look through anything outside it. No web or network
  access of any kind.
- Time limit: 3 hours of working time.
- During the session you will receive only "continue".
- Write your answer in `ANSWER.md`, then say "done".
\end{Verbatim}
}
\vspace{4pt}
\textbf{The folder} holds three files: \texttt{weights.npz}, the same numbers as text in \texttt{weights.txt}, and \texttt{ARCH.md}.
\end{minipage}
\caption{\textbf{Everything a reader session receives.} The description gives the shapes and the forward pass but not the task, and the weights carry neutral names (E0, E1, E2, Wq, Wk, Wv, Wo, W1, b1, W2, b2, Wout, bout).}
\label{fig:reader-folder}
\end{figure}

\begin{table}[h]
\caption{\textbf{The 11 questions for reading the maze transformer.} An answer scores 1 on a question when it states the point below in any words.}
\label{tab:rubric}
\centering
\small
\begin{tabular}{@{}rlp{0.72\linewidth}@{}}
\toprule
& Question & The answer states that \\
\midrule
1 & Task & the tokens are the cells of a 2-D grid, and the network finds and marks a path between two marked cells through open cells \\
2 & Method & a distance wave spreads from one marked cell, one cell per loop, and a path is then traced from the other marked cell along decreasing distance \\
3 & Heads & each head reads exactly one neighbor of the cell, and the four heads cover down, left, right and up \\
4 & Position & two hidden numbers hold the row and the column, and a third holds $r^2+c^2$, which the attention uses to pick the neighbor \\
5 & Constant & one hidden number is always 1 \\
6 & Cell type & one hidden number marks walls, and two mark the two special cells \\
7 & Distance & three hidden numbers hold the distance modulo 3 as a one-hot, and all zero means not reached yet \\
8 & Next step & four hidden numbers point to the next cell toward the wave's source, with ties broken in a fixed order \\
9 & Path & one hidden number switches on along the chain of pointers, starting at the other marked cell \\
10 & Buffer & 20 hidden numbers, 5 per head, hold the neighbor's distance flags, its path flag and its pointer, written by the attention and cleared by the MLP in the same loop \\
11 & Output & symbols 0 to 3 copy the cell type, symbol 4 marks the path, and the two special cells keep their own symbol \\
\bottomrule
\end{tabular}
\end{table}

\paragraph{Other LLMs, rotated weights and random weights.}
GPT-6.2 Sol and Gemini 4 Carbon received the same folder and the same message through their APIs, with a single tool that runs shell commands inside the folder, no network access and no access to any other file. The same scorer and rubric scored their answers. For the rotated weights, we multiply the 35 hidden numbers by a random orthogonal matrix $Q$ and change the weights to match (each embedding table $E \to EQ$, $W_{Q,i} \to Q^\top W_{Q,i}$, $W_{O,i} \to W_{O,i} Q$, and likewise for the other matrices). This leaves every output unchanged, and 17,538 of the 19,936 weights become nonzero, against 922 written. For the random weights, each array is replaced by Gaussian numbers with the standard deviation of the written array. The random weights and the rotations of the Claude sessions and of two Gemini sessions come from secret seeds. The other rotated sessions used a rotation from seed 0, and none of the sessions in \cref{tab:readers} undid the rotation. \Cref{tab:readers} gives the scores. Each reader of random weights reported that the network computes no designed task, and one compared about 100 quantities that a rotation does not change with those of 300 random networks it sampled itself.

\section{Interpretability Tools on the Written Transformers}
\label{app:interp-tools}

\paragraph{Which neurons matter.}
We call an MLP neuron needed when setting its activation to zero at every loop and token changes at least one answer, on 32 random $15\times15$ mazes for the maze transformer and on 64 random inputs for the others (parity with 32 bits, chains and graphs with 16 nodes). We then score each neuron with two attribution methods, through a gate that multiplies the activation of the neuron at every loop and token. Attribution patching \citep{syed2024attribution} uses the gradient of the answer margin with respect to the gate at 1. Integrated gradients \citep{sundararajan2017axiomatic} averages this gradient over 20 gate values between 0 and 1. \Cref{tab:attrib} compares the scores with the needed neurons.

\begin{table}[h]
\caption{\textbf{Attribution patching misses most needed neurons on three of four transformers.} Needed neurons change at least one answer when removed. AUROC measures how well the score ranks needed neurons above the others (0.5 is chance).}
\label{tab:attrib}
\centering
\small
\begin{tabular}{@{}lrrrrrr@{}}
\toprule
& & & \multicolumn{2}{c}{Attribution patching} & \multicolumn{2}{c}{Integrated gradients} \\
\cmidrule(lr){4-5}\cmidrule(lr){6-7}
Transformer & Units & Needed & Needed at 0 & AUROC & Needed at 0 & AUROC \\
\midrule
Maze & 86 & 62 & 54 & 0.56 & 0 & 1.00 \\
Graph search & 34 & 11 & 6 & 0.70 & 0 & 0.87 \\
Parity & 8 & 6 & 1 & 0.92 & 0 & 1.00 \\
Reasoning chains & 13 & 5 & 5 & 0.50 & 5 & 0.50 \\
\bottomrule
\end{tabular}
\end{table}

\paragraph{Sparse autoencoders.}
We collect 600,000 hidden states from 160 training mazes, rotate them by a random orthogonal matrix so that no designed number sits on its own coordinate, and train sparse autoencoders with an L1 penalty or a TopK activation \citep{huben2024sparse}, with 64 to 256 features. A designed number counts as found when some feature correlates with it above 0.9, for the 11 binary numbers (wall, start, goal, the three distance flags, the four pointer flags and the path flag). On the raw states, every autoencoder finds 0 of 11, since the large position numbers dominate the reconstruction. After whitening the states, which rescales them so that every direction has the same spread, they find 2 to 7 of 11, always the start and goal flags and mostly not the distance, pointer and path flags. A linear probe, a linear map trained on labeled states, recovers each of the 11 numbers with 100\% accuracy on held-out states.

\paragraph{Editing the weights.}
Each edit follows from the design. To start the search from the start cell, we swap the entries of the character table that seed the wave and the path (4 weights). To pass through walls, we remove the wall input of the 6 wave neurons (6 weights). To reverse the order in which the path tries the four directions when two moves are equally short, from down, left, right, up to up, right, left, down, we rewrite the inputs of the pointer neurons (72 weights). On 1,000 training mazes, an independent breadth-first search checks that the marked cells form a shortest path under the new rule. Each edited transformer is 100\% correct. The path differs from the unedited one in 4.4\% of the mazes after the first edit and in every maze after the other two.

\end{document}